\documentclass[10pt,twocolumn,letterpaper]{article}

\usepackage[pagenumbers]{cvpr} %

\usepackage{multirow}
\usepackage{fontawesome5}

\newcommand{\inputkinematic}{\faSitemap}

\definecolor{outlineviolet}{RGB}{92,63,140}

\usepackage{colortbl}
\definecolor{rankgreen}{RGB}{152,200,63}
\colorlet{rankgreenlight}{rankgreen!40}
\newcommand{\rankbest}[1]{\cellcolor{rankgreen}#1}
\newcommand{\ranksecond}[1]{\cellcolor{rankgreenlight}#1}
\newcommand{\rankbestpart}[1]{{\setlength{\fboxsep}{1pt}\colorbox{rankgreen}{#1}}}
\newcommand{\ranksecondpart}[1]{{\setlength{\fboxsep}{1pt}\colorbox{rankgreenlight}{#1}}}

\definecolor{annored}{RGB}{255,0,0}
\definecolor{annoyellow}{RGB}{215,160,0}

\colorlet{agentpurple}{outlineviolet}  %
\newcommand{\agenttext}[1]{\textcolor{agentpurple}{#1}}   %
\makeatletter
\let\agent@sect\@sect
\def\@sect#1#2#3#4#5#6[#7]#8{\agent@sect{#1}{#2}{#3}{#4}{#5}{#6}[#7]{{\color{black}#8}}}
\let\agent@ssect\@ssect
\def\@ssect#1#2#3#4#5{\agent@ssect{#1}{#2}{#3}{#4}{{\color{black}#5}}}
\renewcommand\@seccntformat[1]{{\color{black}\csname the#1\endcsname\quad}}
\makeatother

\newcolumntype{H}{>{\setbox0=\hbox\bgroup}c<{\egroup\hspace*{-2\tabcolsep}}}  %

\newcommand{\tbd}{\textcolor{outlineviolet}{--}}

\definecolor{cvprblue}{rgb}{0.21,0.49,0.74}
\usepackage[pagebackref,breaklinks,colorlinks,allcolors=cvprblue]{hyperref}

\def\confName{CVPR}
\def\confYear{2027}

\title{ArticuLatent: Grounding Articulation in Generative Latent Space}

\author{Jiayi Liu$^{1,2}$ \quad Bowen Wen$^1$ \quad Zixi Liu$^1$ \quad Yan Chang$^1$ \quad Soha Pouya$^1$ \\ \quad Stan Birchfield$^1$ \quad Tianwei Shen$^1$ \quad Hesam Rabeti$^1$ \\
$^1$NVIDIA \quad $^2$Simon Fraser University
}

\begin{document}
\maketitle

\begin{abstract}
Creating articulated 3D assets requires precise part geometry modeling and joint estimation, which remain challenging under scarce articulation supervision.
Recent advances in static 3D generation offer a promising solution, allowing us to decouple geometry modeling from articulation reasoning.
In this work, we repurpose a pretrained 3D generator as a geometric feature backbone for articulation grounding.
Its spatially structured latents and intermediate flow features preserve fine-grained surface detail while capturing object-wide context, providing geometric knowledge on which articulation supervision can build.
We introduce \textit{ArticuLatent}, a model that decodes these features through a kinematics-guided architecture.
Given a single point click per moving part and a kinematic graph supplied by a VLM agent, three lightweight decoders perform part segmentation, label upsampling, and relation-conditioned joint estimation.
Trained on just 18K articulation-supervised assets (approximately 12\% of the training assets used by prior work), ArticuLatent achieves superior performance on synthetic benchmarks, transfers to noisy real-world scans, and supports single-image articulated asset creation when paired with an image-to-3D generator.

\end{abstract}

\section{Introduction}
\label{sec:intro}
Enabling robots to assist in everyday life requires a deep understanding of the diverse objects we interact with. \textit{Real2sim} supports this goal by reconstructing real-world data in simulation for policy training and evaluation~\cite{chen2024urdformer, ranawaka2026simfoundry,zhu2026learning}. While static asset generation has advanced rapidly~\cite{xiang2025structured,lai2025hunyuan3d,chen2026sam3d}, %
transforming such geometry into articulated assets remains challenging: it necessitates decomposition into rigid parts and specification of their kinematic properties.
Automating this process accurately and at scale remains an open challenge.

Learning to model articulated objects is constrained by the scarcity of annotated data. 
Single-image articulated generators~\cite{liu2026pact,cao2025physxanything,he2025spark,li2025urdfanything} jointly synthesize part geometry and kinematics, requiring training examples that support both geometric diversity and motion modeling. 
Building on the paradigm of decoupling geometry synthesis from articulation reasoning~\cite{le2024articulate,li2026particulate,li2026instructparticulate}, shape modeling leverages abundant static 3D assets while focusing learning on the part decomposition and motion analysis.
In this work, we take this connection a step further and ask: can a pretrained 3D generator provide not only geometry but also representations that can be used to ground articulation?

\begin{figure}[t]
    \centering
    \includegraphics[width=\linewidth]{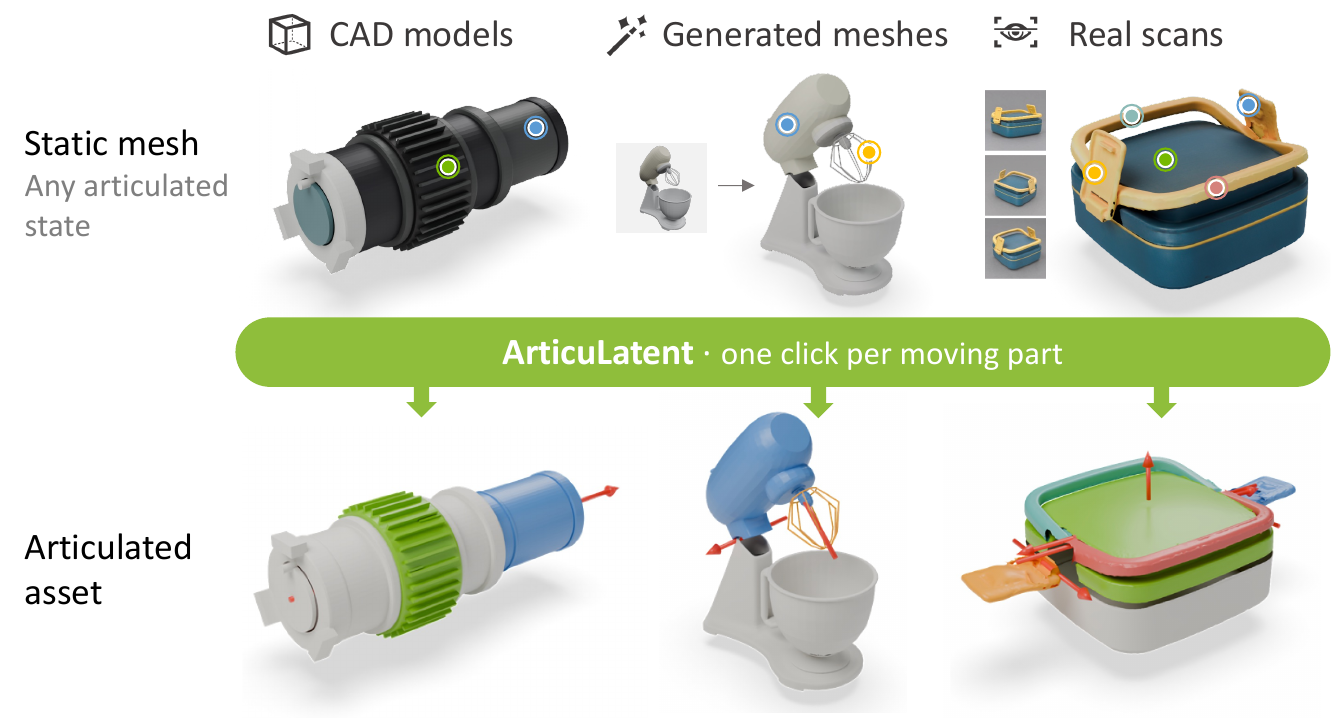}
    \vspace{-1em}
    \caption{
    \textbf{ArticuLatent turns static meshes into articulated assets.}
    Accepting as input a CAD model, generated mesh, or real-world scan in any articulated state, ArticuLatent decomposes the input shape into moving parts guided by point clicks (colored dots) while estimating articulation axes and parameters (red arrows).
}

    \label{fig:teaser-small}
\end{figure}

Articulation grounding requires representations that capture object-wide context for partitioning, provide fine-grained geometry for precise part boundaries, and encode spatial relationships for joint estimation.
Earlier approaches struggle to meet all these criteria.
While specialized encoders are trained directly on articulated datasets, the small size of these datasets limits their generalization~\cite{wang2019shape2motion, yan2019rpmnet}.
Semantic part field priors~\cite{liu2025partfield} are used to initialize the point cloud encoder~\cite{li2026particulate,li2026instructparticulate} but they emphasize semantic grouping over kinematic grouping, and they struggle with interior structures due to distillation from 2D mask projections.
More recently, FunArt~\cite{rotondi2026funart} leverages VAE latent features from TRELLIS.2~\cite{xiang2026trellis2}, which are designed for local detail compression, but these discard structural context needed for relational reasoning.

In contrast, we propose to use the latent features from the \emph{generator} of TRELLIS.2.
This decision stems from the observation that intermediate features in 3D flow-matching models capture complementary cues, since their training objective encourages the preservation of rich geometric details and the alignment of local structures within the object context, thereby ensuring high shape fidelity during denoising. 
Specifically, we employ the VAE latent space of TRELLIS.2 to encode the mesh, which we subsequently feed into the pretrained flow transformer, extracting \textit{intermediate features} from its middle layer. These serve as the upstream feature input for our articulation grounding.

Building on this insight, we introduce \textit{ArticuLatent}, a model that grounds articulation in the generative representation of TRELLIS.2~\cite{xiang2026trellis2}.
ArticuLatent formulates the grounding task as promptable decoding.
Given point clicks and a kinematic graph inferred by VLM agents with their powerful reasoning capabilities, 
it grounds these spatial and kinematic prompts via three coupled lightweight decoders:
(1) a \textit{click-prompted segmentor} that associates object voxels with the clicked part prompts, partitioning an arbitrary number of moving parts and a static remainder in a single pass;
(2) a \textit{relation-prompted motion decoder} that estimates articulation parameters for each joint specified in a kinematic graph; and
(3) a \textit{label upsampler} that refines part assignments at higher voxel resolution to recover precise boundaries before projecting them onto the input mesh.

We systematically evaluate our approach on three synthetic benchmarks~\cite{xiang2020sapien,iliash2026artiverse,lightwheel2025simready}, and we introduce a real-world benchmark based on the ARCTIC~\cite{fan2023arctic} and AKB-48~\cite{liu2022akb} datasets. 
Trained on 
only a fraction of the data scale used by
\cite{li2026instructparticulate}, \textit{ArticuLatent} achieves state-of-the-art performance and strong generalization across diverse settings and benchmarks. 
Moreover, beyond articulating a given mesh, we also demonstrate articulated object generation under the single-image conditional setting. 
Our contributions are:
\begin{itemize}[leftmargin=*]
    \item \textbf{Generative latent for articulation grounding.} We demonstrate that intermediate features from a pretrained 3D flow transformer enable superior articulation grounding compared with semantic part fields or reconstructive latents alone, by jointly encoding fine-grained geometry details, object-wide context, and spatial relations.
    \item \textbf{Lightweight articulation decoding framework.} We design a series of lightweight learnable modules operating on generative latents that propagate point prompts for part partitioning, upsample segmentation to high-resolution voxels for sharp boundaries, and condition kinematic trees for motion joint estimation.
    \item \textbf{State-of-the-art performance and generalization.}
    Trained on only 12\% of prior data scale,
    ArticuLatent achieves state-of-the-art accuracy on part decomposition and joint estimation across benchmarks, transfers to noisy real-world 3D scans, and directly extends image-to-3D generation to articulated object reconstruction.
\end{itemize}

\section{Related Work}
\label{sec:related-work}

\paragraph{Articulated object reconstruction.}
Articulated objects have been studied from various
observation setups~\cite{liu2025survey}. Reconstruction methods recover parts and
joints from multi-view images~\cite{liu2023paris,weng2024neural,guo2025articulatedgs,wu2025reartgs,liu2025building,yuan2025larm,li2025art,wang2026artico},
from sparse or pose-free views~\cite{deng2025paoli}, or from
video~\cite{kerr2024robot,xia2025drawer}, and they typically require
dense observations of the object in multiple states. Generative methods learn to synthesize articulated
objects~\cite{lei2023nap} and condition the generation using 
graphs~\cite{liu2024cage}, part layout~\cite{gao2025meshart}, partial point
clouds~\cite{kreber2025guiding}, images of two states~\cite{wu2025dipo}, a single image~\cite{liu2024singapo,liu2026pact,cao2025physx,cao2025physxanything,he2025spark,li2025urdfanything,wu2026urdfanythingplus,chen2025artilatent}, and multi-modality~\cite{cao2026physxomni}. 
These methods train or fine-tune a
generative model to learn prior from existing articulated datasets~\cite{xiang2020sapien,jin2025artvip,sun2025arti,lian2025infinite,joshi2025infinigen}, but are constrained on generalization by the data scale. ArticuLatent instead decouples geometry modeling from articulation reasoning, which is motivated by narrowing the task scope to trade for better generalizability.
Agentic generators~\cite{zhou2026articraft,shui2026articad} manage to write scripts using existing SDKs to create articulated assets. Inheriting the strong reasoning capability of VLMs, they reason well about the articulated elements, 
but model the shape and joints only as precisely as their geometric tools allow.
ArticuLatent uses an agent only to specify the structure and learns its geometric realization. 

\paragraph{Articulating static 3D shapes.}
Predicting how a static shape moves has a long history, from mobility
prediction with metrics learning~\cite{hu2017learning} to part
segmentation and motion regression on point
clouds~\cite{wang2019shape2motion,yan2019rpmnet,jiang2022ditto}. S2O~\cite{iliash2024s2o} and
GEOPARD~\cite{goyal2025geopard} focus on openable parts articulation. Particulate~\cite{li2026particulate} generalizes beyond openable objects, Articulate AnyMesh~\cite{qiu2025articulateanymesh} and Rest2Art~\cite{lee2026rest2art}
combines VLM reasoning with segmentation tools and geometric heuristics or motion priors from video diffusion models.
Instruct-Particulate~\cite{li2026instructparticulate} scales the feed-forward inference with more data, and adds control through
kinematic structure, part names, and optional point prompts, which partially overlaps with inputs that ArticuLatent takes, and is
our closest baseline. 
It operates on point-sampled
PartField~\cite{liu2025partfield} features and aggregates per-point joint votes
over each predicted part.
ArticuLatent differs in its input feature prior used, and also in its decoding model designs.

\paragraph{Generative prior for perception tasks.}
Features of image diffusion models support segmentation and correspondence,
and depend on the layer and noise level at which they are
read~\cite{baranchuk2022ddpmseg,tang2023dift,luo2023hyperfeatures,stracke2025cleandift}.
In 3D, structured latents~\cite{xiang2025structured,xiang2026trellis2,wu2026gator} encode
detailed geometry and appearance on a sparse voxel grid, which is explored in
SegviGen~\cite{li2026segvigen} to repurpose the TRELLIS.2 flow model for part
segmentation by generating color codes. Closest to our work, the concurrent
FunArt~\cite{rotondi2026funart} encodes objects into TRELLIS.2 VAE feature only as a structural
prior. We both find TRELLIS.2 latent to be a
strong prior for articulation, supporting the premise. 
Yet ArticuLatent differs in how much of the generator it uses and how we decode the feature. Beyond the VAE
latent that focuses on the local geometric details, we also read more contextual feature from the
flow transformer.
With our promptable articulator design, we can achieve more accurate part and articulation grounding. 
We later demonstrate the advantage of our design in the ablation studies.
 
\section{Method}
\label{sec:method}
\begin{figure}[t]
    \centering
    \includegraphics[width=\linewidth]{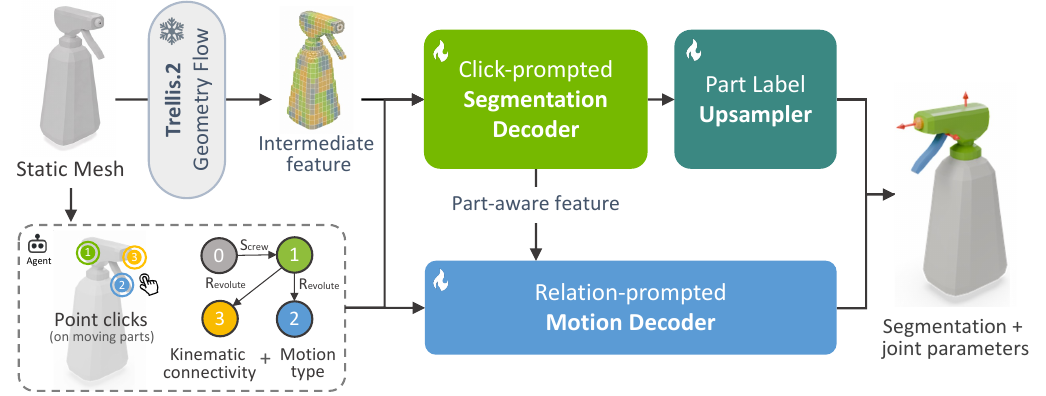}
    \caption{\textbf{Method overview.} Given a static mesh and a
    kinematic prompt from a VLM agent, consisting of a click on each
    moving part and a kinematic graph, we encode the mesh with the frozen
    TRELLIS.2 flow transformer to obtain per-voxel features. Then we train three lightweight decoders. The click-prompted segmentation decoder
    lets the clicked voxels gather the object voxels of its part (see \cref{fig:seg-decoder}). It is followed by an upsampler that learns to populate and refine the voxel labels to higher resolution (see \cref{fig:upsampler}). The kinematic graph specifies
    part dependency and joint type, from which the
    motion decoder learns to estimate joint axis and motion limits for each joint (see \cref{fig:motion-decoder}). 
    }
    \vspace{-0.5em}
    \label{fig:pipeline}
\end{figure}

Given a static 3D mesh and kinematic prompts, ArticuLatent partitions the shape into movable parts and estimates the motion parameters of each joint.
A VLM agent is used for the kinematic prompts, which specify a 3D click per each movable part, a kinematic tree defining parent-child relationships, and the motion type of each joint.
For each joint, its axis direction, travel limits, and a pivot point (for rotational joints) are predicted.
\cref{fig:pipeline} summarizes the overall pipeline. 
We design three lightweight decoders to ground kinematic prompts from the TRELLIS.2~\cite{xiang2026trellis2} latent space into precise geometric realization of the articulation.
Next, we describe each component in the pipeline.

\subsection{Specifying the Kinematic Structure}
\label{sec:structure}

At inference time, the kinematic prompts are automated from a VLM agent.
We instruct the agent to inspect the input mesh by rendering with flexible camera control as needed, 
click moving parts on the multi-view renderings, and then specify parent-child relationships and motion type for each joint.
Each click is depth-lifted onto the visible surface voxel as a spatial prompt for our downstream articulator. More prompting details are in the supplementary.

\subsection{Features from a Frozen Generator}
\label{sec:features}

TRELLIS.2~\cite{xiang2026trellis2} represents meshes as O-Voxels and compresses them into a
structured latent: 32 feature channels on the $N$ occupied voxels
of a $64^3$ grid, which describes fine-grained local geometry.
To enrich the object context, we further take the generator's flow transformers as our feature extractor,
whose attention relates every voxel to the rest of the object.
Specifically, we run the frozen
shape flow model on the VAE-encoded feature at timestep 0, and read the hidden states from the middle block. After normalization, this intermediate feature is projected to a 512-dimensional feature $\mathbf{F}_i$ for each
voxel $i$, serving as the input to our segmentation and motion decoders. 
We study the choice of block and positional encoding in
the supplementary.

\subsection{Prompted Part Segmentation}
\label{sec:seg}

\begin{figure}[t]
    \centering
    \includegraphics[width=\linewidth]{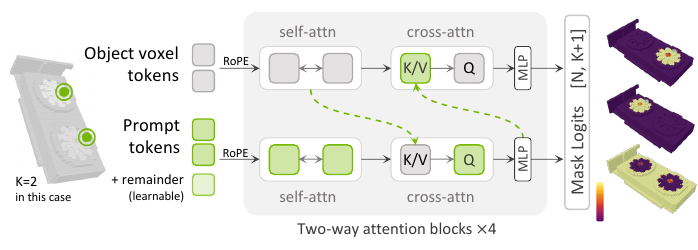}
    \vspace{-2em}
    \caption{\textbf{Segmentation decoder.} Projected from TRELLIS.2 generator features, object voxel tokens and
    prompt tokens (one per clicked part plus a learnable remainder token), information is exchanged via
    two-way attention blocks: each stream applies self-attention and then
    cross-attends to the other. The similarity between voxel and prompt
    embeddings yields mask logits that partition the object into the
    clicked parts and the remainder.}
    \label{fig:seg-decoder}
    \vspace{-0.5em}
\end{figure}

As shown in \cref{fig:seg-decoder}, the segmentation decoder learns to assign every object voxel to one of the $K$ clicked parts
or to a remainder that holds everything not clicked, including the static
base. Because the parts are prompted by the clicks rather than defined by a fixed
vocabulary, the decoder must handle any number of parts and be equivariant to
their order.

\paragraph{Prompt tokens.} A click $p_k$ is a voxel index, and its token is
initialized with the feature $\mathbf{F}_{p_k}$ at that voxel plus a learned embedding to indicate the prompt voxel, shared by
all clicks. There is no separate prompt encoder and no part identity
embedding, so the decoder is permutation-equivariant in the clicks. The
remainder is represented by an additional query token, initialized with a learned embedding plus a
projection of the mean object feature.

\paragraph{Decoder.} As shown in \cref{fig:seg-decoder}, four two-way attention blocks, in the spirit of
SAM~\cite{kirillov2023sam}, update the voxel tokens and the $K{+}1$ prompt queries.
Each block applies voxel self-attention, prompt self-attention, and
prompt-to-voxel and voxel-to-prompt cross-attention, followed by MLPs on both streams.
Positions enter through 3D rotary embeddings~\cite{su2024roformer} on voxel
coordinates, and each query takes the phase of its clicked voxel, so a click
carries both what it points at and where.
During training, each object receives one click on each part (up to 20 parts, or randomly sampled when there are more), and everything not clicked falls into the remainder. In this way, we train the model to follow our guidance to segment the parts of interest, fully leveraging multiple datasets that annotate at certain granularities.

\paragraph{Output and loss.} Each voxel's logit for a part is the scaled
cosine similarity between the voxel's embedding and the part's query, and a
softmax over the $K{+}1$ columns partitions the object. Targets are soft at
part boundaries, where a voxel covers several parts. We minimize a
class-balanced focal loss~\cite{lin2017focal} plus a Dice
loss~\cite{milletari2016vnet} over the clicked parts. 

\begin{figure}[t]
    \centering
    \includegraphics[width=\linewidth]{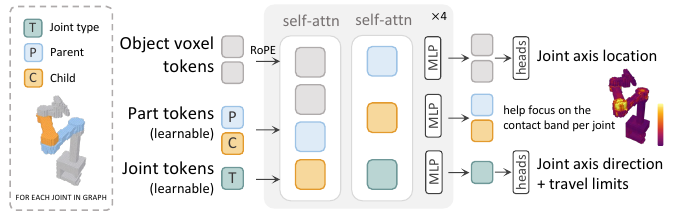}
    \vspace{-1em}
    \caption{\textbf{Motion decoder.} For each joint in the
    kinematic graph, learnable part tokens with parent and child roles and a
    joint token embedded with the joint type pass through self-attention blocks
    together with the object voxel tokens. The part tokens act as messengers:
    they alternately attend to the voxels and to the joint token, relaying
    joint-related evidence and focusing on regions useful for the joint (right:
    attention heatmap from a child token to the voxels). Heads on the voxel tokens
    predict the axis location, and heads on the joint token the axis direction
    and the travel limits.}
    \label{fig:motion-decoder}
    \vspace{-0.5em}
\end{figure}

\subsection{Relation-Conditioned Joint Estimation}
\label{sec:joint}

For each prompted joint, the motion decoder estimates its axis direction, travel limits, and pivot, given the joint type and the parent-child connectivity in the kinematic graph.
A joint relates two parts, and its axis is determined mainly by the geometry
where they meet, conditioned by the type. The decoder therefore learns to
gather evidence from the corresponding pair of parts by attention, as shown in \cref{fig:motion-decoder}.

\paragraph{Part, joint, and voxel tokens.} Each joint is represented by a joint token
and by part tokens for its parent and child. The joint token is a learned
embedding of the given joint type, so it guides the part tokens to look for geometric evidence for a certain type. The part tokens are learnable, with a
role embedding that tells parent from child. To know which part they stand
for, they are anchored to that part's prompt voxel with part-aware features from the segmentation decoder. A static parent is anchored to the remainder query
as no click is associated. The voxel tokens are fused with the segmentation decoder's embeddings, which carry part-aware information, and a projection
of the shape-flow feature at the same voxel, which injects the local geometry.

\paragraph{Decoder.} As shown in \cref{fig:motion-decoder}, the decoder consists of four blocks that alternate between two types of self-attention: one among a joint’s own tokens (i.e., its joint token and its parent and child part tokens), and another over all part tokens together with all voxel tokens. In this shared stream, the part tokens exchange geometric evidence with voxel tokens by carrying the guidance from the joint token, and the joint token collects that evidence through
its part tokens, which act as a bottleneck for geometric information and are observed to help attention focus more on the contact band between the two connected parts as visualized.   

\begin{figure}[t]
    \centering
    \includegraphics[width=0.95\linewidth]{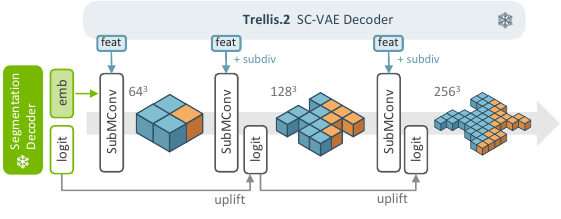}
    \vspace{-1em}
    \caption{\textbf{Label upsampler.} Starting from the segmentation
    decoder's $64^3$ logits, each stage uplifts the parent logits to the cells
    that the frozen TRELLIS.2 SC-VAE decoder subdivides, and a submanifold
    convolution over the segmentation embedding and the decoder's features at
    that scale adds a residual logit, upsampling labels from $64^3$ to $128^3$ to $256^3$ resolution.}
    \label{fig:upsampler}
    \vspace{-0.5em}
\end{figure}

\paragraph{Joint parameterization.} From the updated joint token, we regress an axis
direction $\mathbf{d}$, a point on the axis, and the travel limits. We
supervise the axis direction through $\mathbf{d}\mathbf{d}^{\top}$, which does not depend on its sign.
For non-prismatic joints, we predict the joint pivot by the point on the axis line closest to the origin, which removes the freedom of sliding along the axis.
Travel limits are predicted relative to the observed joint state $s$, since
the input may show the object in any pose. We regress a half range $h>0$ and
the position $\rho\in[-1,1]$ of $s$ within the range, which give the lower and
upper limits $s-h(1+\rho)$ and $s+h(1-\rho)$; for example, $\rho=-1$ places
the observed state at the lower limit. Because $\mathbf{d}$ is defined only up
to sign, and flipping it reverses the direction of motion, we obtain $\rho$ by
projecting a predicted vector onto $\mathbf{d}$: flipping $\mathbf{d}$ negates
$\rho$ and swaps the two limits, so the predicted motion is unchanged. 

\begin{figure*}[t]
    \centering
    \vspace{-0.5em}
    \includegraphics[width=\linewidth]{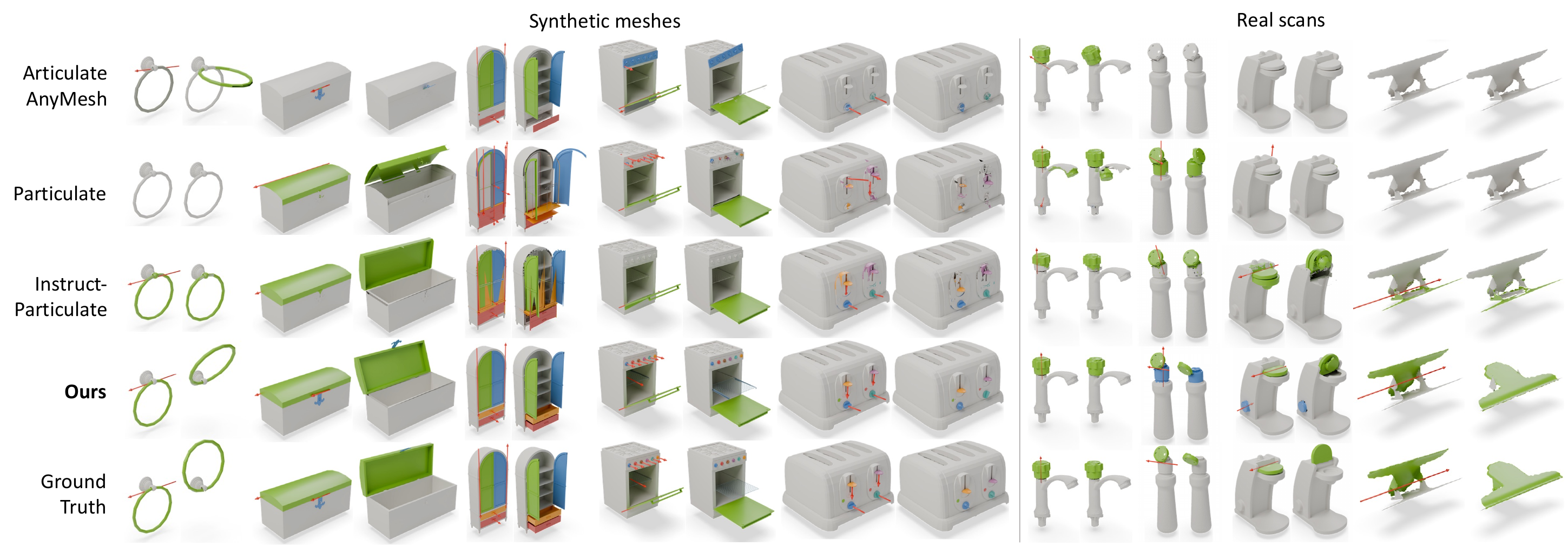}
    \vspace{-1.5em}
    \caption{\textbf{Qualitative comparison} on synthetic and real-scanned meshes. 
    Rows show each method and the ground truth. 
    For each object, the left view shows the
    predicted parts and axes in the given state, and the right view the farthest
    articulated state. 
    ArticuLatent shows better precision and
    generalization to noisy meshes overall, whereas the baselines often omit small parts, mislabel at
    part boundaries, or predict joints wrongly. 
    Note that a tilted axis articulates a part along the wrong path, and an
    under-predicted range barely moves it. 
     }
    
    \vspace{-0.5em}
    \label{fig:qualitative}
\end{figure*}

\paragraph{Dense head for joint pivot prediction.} 
Joint-axis location often depends on small contact regions, such as a thin hinge.
Directly regressing a pivot from a single joint token can obscure this local evidence.
It requires the joint token to pool evidence from part tokens and map that summary to coordinates, so small errors in the pooled evidence become large errors in position. 
We therefore design a per-voxel head that reads the updated voxel tokens of the child part to 
(1) classify whether a voxel lies within a
small radius of the axis to narrow down the relevant voxels around the joint axis; and 
(2) regress each voxel's offset to the closest point on the axis, so that the confident voxels can vote for the pivot. 
The child membership is defined by the predicted mask at test time. 
We empirically find that the median of the projected points is 1.5--3$\times$ more reliable than a direct regression at test time, and we choose to only fall back to the regressed pivot when all voxels are in low confidence. We ablate the difference in the supplementary.

\subsection{Part Label Super-Resolution}
\label{sec:upsampler}

Articulating on the $64^3$ latent grid keeps the decoders efficient, but a
$64^3$ cell is coarse: it can lose accuracy for thin parts and part boundaries. 
So rather than segmenting at high resolution from the
start, which would multiply the memory cost, we train a lightweight
label upsampler as a separate stage. 
As shown in \cref{fig:upsampler}, we reuse the frozen SC-VAE decoder from TRELLIS.2 to up-sample the latent in steps up to $256^3$ resolution, deciding which cells to subdivide and computing
a feature for each child. 
At every scale, a submanifold $3^3$ sparse convolution mixes each cell with its neighbors, so a cell can refer to the adjacent cells for labeling.
At each subdivision, each child cell inherits its parent's logits and adds a
residual predicted from a fusion of our segmentor's last embeddings and the VAE
features. 
The residual is conditioned on the parent's label distribution (i.e., its per-part log-probabilities) through zero-initialized per-cell, per-part MLPs. 
So training starts from the coarse labels and learns to leave confident regions unchanged while revising uncertain cells. The upsampler is supervised with
$256^3$ labels computed from the mesh. Finally, each mesh face takes the
area-weighted label probabilities of the cells it covers.

\section{Experiments}
\label{sec:experiments}

\subsection{Experimental Setup}
\label{sec:setup}

\paragraph{Training data.} 
We train on 18.1K articulated assets collected from
PartNet-Mobility~\cite{xiang2020sapien}, GRScenes~\cite{wang2024grutopia},
Articraft~\cite{zhou2026articraft}, and Artiverse~\cite{iliash2026artiverse}.
The first three sources and splits are shared with Instruct-Particulate, whose 150K objects
further include generic and pseudo-labeled parts.
Assets are converted to a shared frame
aligned by dataset convention. We pose each object in one resting state and up to 11 sampled articulated states via forward kinematics. Each posed asset is voxelized into O-Voxels at $1024^3$ as preprocessing. Part
labels are stored as fractional voxel-to-part memberships, so multiple parts can share a voxel at part boundaries. 
For robustness in practice, we apply data augmentation by randomly rotating objects around the vertical axis to relax the object-orientation assumption, and adding Gaussian noise to the input shape latent to imitate imperfect geometry in generated or scanned meshes.
Please check the supplementary material for more details and ablation.

\begin{table*}[t]
    \centering
    \small
    \setlength{\tabcolsep}{4.5pt}
    \caption{\textbf{Articulating  meshes} on our synthetic test split. 
Segmentation is measured with area-weighted mIoU on shared surfaces.
AE is the sign-agnostic joint-axis angular error; LE the axis
location error (cm, objects normalized to 1~m box) for non-prismatic joints;
E$_\alpha^\varphi$ and E$_\alpha^{\varphi,\text{tree}}$ follow
ArticulateArena~\cite{he2026articulatearena}. Part and edge matching,
mIoU$_\text{surf}$, and E$_\alpha^{\varphi,\text{tree}}$
penalize unmatched parts; the other metrics use matched parts only.
The top rows show the full pipeline comparison
(\protect\rankbestpart{best}/\protect\ranksecondpart{second best}); the bottom rows show performance given the oracle kinematic prompt (bold: better).
    }
     \vspace{-0.5em}
    \label{tab:main-mesh}
    \resizebox{0.9\linewidth}{!}{%
    \begin{tabular}{l c cc c ccccc cc}
        \toprule
        & Prompts & \multicolumn{2}{c}{Part matching}
        & \multicolumn{1}{c}{Segmentation} & \multicolumn{5}{c}{Motion joint} & \multicolumn{2}{c}{Graph edge} \\
        \cmidrule(lr){2-2}\cmidrule(lr){3-4}\cmidrule(lr){5-5}\cmidrule(lr){6-10}\cmidrule(lr){11-12}
        Method & \inputkinematic & Prec.$\uparrow$ & Rec.$\uparrow$ & $\text{mIoU}_{\text{surf}}\uparrow$ & Type acc.$\uparrow$ & AE ($^\circ$)$\downarrow$ & LE (cm)$\downarrow$ & E$_\alpha^\varphi$$\downarrow$ & E$_\alpha^{\varphi,\text{tree}}$$\downarrow$ & Prec.$\uparrow$ & Rec.$\uparrow$ \\
        \midrule
        Articulate AnyMesh~\cite{qiu2025articulateanymesh} & VLM & 0.516 & 0.310 & 0.291 & 0.943 & 21.2 & \ranksecond{2.06} & N/A & N/A & 0.487 & 0.295 \\
        Particulate~\cite{li2026particulate} & N/A & 0.707 & 0.604 & 0.535 & 0.917 & 13.7 & 4.06 & 0.273 & \ranksecond{1.47} & 0.652 & 0.569 \\
        Instruct-Particulate~\cite{li2026instructparticulate} & VLM & \ranksecond{0.907} & \ranksecond{0.720} & \ranksecond{0.607} & \ranksecond{0.954} & \ranksecond{11.2} & 3.66 & \ranksecond{0.269} & 1.48 & \ranksecond{0.858} & \ranksecond{0.688} \\
        \textbf{Ours} & VLM & \rankbest{0.920} & \rankbest{0.888} & \rankbest{0.830} & \rankbest{0.961} & ~~\rankbest{8.2} & \rankbest{1.33} & \rankbest{0.166} & \rankbest{0.94} & \rankbest{0.884} & \rankbest{0.848} \\
        \midrule
        Instruct-Particulate~\cite{li2026instructparticulate} & GT & 0.900 & 0.887 & 0.704 & 0.996 & 12.0 & 4.74 & 0.236 & 1.00 & 0.879 & 0.866 \\
        \textbf{Ours} & GT & \textbf{0.985} & \textbf{0.964} & \textbf{0.906} & \textbf{1.000} & ~~\textbf{6.5} & \textbf{1.05} & \textbf{0.125} & \textbf{0.53} & \textbf{0.977} & \textbf{0.957} \\
        \bottomrule
    \end{tabular}}
\end{table*}

\begin{table*}[t]
    \centering
    \small
    \caption{\textbf{Articulating real scans} from
    ARCTIC~\cite{fan2023arctic} and AKB-48~\cite{liu2022akb}.
    Since scans are partially annotated, only part recall is presented (precision would penalize correct but unannotated parts). Other metrics
    and notation follow \cref{tab:main-mesh}.
    }
     \vspace{-0.5em}
    \label{tab:real-scans}
    \resizebox{0.9\linewidth}{!}{%
    \begin{tabular}{l c c c ccccc c}
        \toprule
        & Prompts & Matching & \multicolumn{1}{c}{Segmentation} & \multicolumn{5}{c}{Motion joint} & Graph edge \\
        \cmidrule(lr){2-2}\cmidrule(lr){3-3}\cmidrule(lr){4-4}\cmidrule(lr){5-9}\cmidrule(lr){10-10}
        Method & \inputkinematic & Recall$\uparrow$ & mIoU$_{\text{surf}}\uparrow$ & Type acc.$\uparrow$ & AE ($^\circ$)$\downarrow$ & LE (cm)$\downarrow$ & E$_\alpha^\varphi$$\downarrow$ & E$_\alpha^{\varphi,\text{tree}}$$\downarrow$ & Recall$\uparrow$ \\
        \midrule
        Articulate-AnyMesh~\cite{qiu2025articulateanymesh} & VLM & 0.478 & 0.520 & 0.835 & 34.8 & \rankbest{2.33} & N/A & N/A & 0.450 \\
        Particulate~\cite{li2026particulate} & N/A & 0.721 & 0.685 & 0.780 & 20.3 & 5.34 & 0.535 & 0.759 & 0.698 \\
        Instruct-Particulate~\cite{li2026instructparticulate} & VLM & \ranksecond{0.840} & \ranksecond{0.747} & \rankbest{0.905} & \ranksecond{18.0} & 6.02 & \ranksecond{0.444} & \rankbest{0.590} & \ranksecond{0.796} \\
        \textbf{Ours} & VLM & \rankbest{0.895} & \rankbest{0.796} & \ranksecond{0.896} & \rankbest{13.5} & \ranksecond{3.28} & \rankbest{0.386} & \ranksecond{0.718} & \rankbest{0.822} \\
        \midrule
        Instruct-Particulate~\cite{li2026instructparticulate} & GT & 0.933 & 0.789 & \textbf{0.998} & 28.5 & 7.57 & 0.487 & 0.603 & 0.923 \\
        \textbf{Ours} & GT & \textbf{0.938} & \textbf{0.835} & 0.996 & \textbf{15.6} & \textbf{3.94} & \textbf{0.318} & \textbf{0.384} & \textbf{0.930} \\
        \bottomrule
    \end{tabular}}
 \vspace{-0.5em}
\end{table*}

\paragraph{Test data.} 
For synthetic evaluation, we benchmark on 964 objects sampled from Lightwheel~\cite{lightwheel2025simready},
PartNet-Mobility~\cite{xiang2020sapien} and Artiverse~\cite{iliash2026artiverse}. 
The protocol follows prior work~\cite{liu2024singapo,li2026instructparticulate} and the expanded Artiverse split inherits their official release.
Lightwheel is an unseen source for every method, and Artiverse adds meshing diversity by curating from 10 repositories. 
To test on real scanned meshes, we introduce a new benchmark by collecting all 11 objects from
ARCTIC~\cite{fan2023arctic} and sampling 135 objects from AKB-48~\cite{liu2022akb} across all categories.
Note that some annotations can be incomplete (e.g., ARCTIC only selects one parts to annotate per object). 
Every object is evaluated in its rest pose and one articulated pose, with all joints
moved to sampled states, and we report the average. 

\paragraph{Settings.} 
In the \emph{mesh-input} setting, each baseline fully automates the articulation reasoning with its proposed pipeline. To separate the VLM reasoning on the kinematic structure and point prompts, we additionally report our method and Instruct-Particulate~\cite{li2026instructparticulate} (IP) when receiving the ground-truth kinematic
tree, the motion type of each joint, and the same click on each part, placed in
the part's medoid; IP additionally receives the name of
each part, as its prompts require. In the \emph{image-input} setting, our pipeline uses TRELLIS.2~\cite{xiang2026trellis2} to
generate the object meshes from input images, instructs GPT-6 Astra~\cite{openai2026gpt6astra} in low effort to specify
the kinematic structure on renders of it, and our trained articulator reasons the articulation.

\paragraph{Baselines.} 
On meshes, we compare with the VLM-driven pipeline Articulate AnyMesh~\cite{qiu2025articulateanymesh} and the
feed-forward models Particulate~\cite{li2026particulate} and
Instruct-Particulate~\cite{li2026instructparticulate}. From an
image, we compare with generators trained on articulated data, one per
paradigm: articulation layout diffusion with geometry retrieval (SINGAPO~\cite{liu2024singapo}), part-centric
generation (PAct~\cite{liu2026pact}), VLM-finetuned generation
(PhysX-Anything~\cite{cao2025physxanything}), autoregressive part
generation (URDF-Anything+~\cite{wu2026urdfanythingplus}), and progressive
structural reasoning backboned with TRELLIS~\cite{xiang2025structured} (MonoArt~\cite{li2026monoart}), and with the agentic
Articraft~\cite{zhou2026articraft} harness on GPT-6 Astra~\cite{openai2026gpt6astra}. 

\paragraph{Metrics.}
We evaluate four aspects of articulation: part discovery (part
matching), part geometry, joint motion, and kinematic structure
(graph edges), as defined in \cref{tab:main-mesh,tab:main-image}. Completeness
metrics penalize missed and extra parts, while others are computed on
matched ones only, which decouples discovery from accuracy. Parts are matched
by surface mIoU $\geq 0.2$ for mesh input, and by gIoU$_\text{bbox}\geq 0.1$ for generated geometries. For motion estimation, we complement joint axis angular error (AE) and axis location error (LE)
with the sample-based metrics of ArticulateArena~\cite{he2026articulatearena}.
More metric explanations are in the caption of \cref{tab:main-mesh} and \cref{tab:main-image}.
All metrics are averaged over objects after aggregating all parts or joints per object.

\begin{table*}[t]
    \centering
    \small
    \setlength{\tabcolsep}{3.5pt}
    \caption{\textbf{Articulating objects from a single image} on our
    synthetic test split. Gen\% is the percentage of successful generation; a failure scores zero precision and
    recall and is excluded from the other metrics. Since predicted and ground-truth geometry differ, parts are compared via
    Hungarian matching and the following geometric metrics: part bounding-box gIoU
    (gIoU$_\text{bbox}$), chamfer distance of whole-object (CD$_\text{object}$) and
    part (CD$_\text{part}$), all at the input pose and in cm. 
    Other metrics and notation follow \cref{tab:main-mesh}.
    }
    \vspace{-0.5em}
    \label{tab:main-image}
    \resizebox{0.95\linewidth}{!}{%
    \begin{tabular}{l c cc ccc ccccc cc}
        \toprule
        & & \multicolumn{2}{c}{Part matching} & \multicolumn{3}{c}{Geometry}
        & \multicolumn{5}{c}{Motion Joint} & \multicolumn{2}{c}{Graph edge} \\
        \cmidrule(lr){3-4}\cmidrule(lr){5-7}\cmidrule(lr){8-12}\cmidrule(lr){13-14}
        Method & Gen\%$\uparrow$ & Prec.$\uparrow$ & Rec.$\uparrow$ & gIoU$_\text{bbox}$$\uparrow$ & CD$_\text{object}$$\downarrow$ & CD$_\text{part}$$\downarrow$ & Type acc.$\uparrow$ & AE ($^\circ$)$\downarrow$ & LE (cm)$\downarrow$ & E$_\alpha^\varphi$$\downarrow$ & E$_\alpha^{\varphi,\text{tree}}$$\downarrow$ & Prec.$\uparrow$ & Rec.$\uparrow$ \\
        \midrule
        SINGAPO~\cite{liu2024singapo} & ~~99.7 & 0.304 & 0.260 & 0.466 & 6.51 & 6.50 & 0.867 & 15.4 & ~~6.9 & 0.315 & 2.50 & 0.172 & 0.141 \\
        PhysX-Anything~\cite{cao2025physxanything} & ~~76.0 & 0.322 & 0.156 & 0.409 & 9.80 & 9.25 & \ranksecond{0.889} & 24.0 & 12.6 & 0.416 & 1.95 & 0.051 & 0.031 \\
        URDF-Anything+~\cite{wu2026urdfanythingplus} & 100.0 & \ranksecond{0.618} & 0.286 & 0.540 & 5.64 & 5.94 & 0.746 & 36.2 & 12.6 & 0.481 & 1.98 & 0.209 & 0.089 \\
        PAct~\cite{liu2026pact} & ~~97.4 & 0.330 & 0.382 & 0.489 & 4.64 & 5.00 & 0.869 & 15.9 & 10.5 & 0.206 & 2.16 & 0.167 & 0.240 \\
        MonoArt~\cite{li2026monoart} & 100.0 & 0.601 & 0.318 & \ranksecond{0.583} & \ranksecond{4.08} & 5.90 & 0.668 & 45.6 & 18.3 & 0.440 & 2.02  & 0.144 & 0.103 \\
        Articraft~\cite{zhou2026articraft} – Astra & ~~90.7 & 0.560 & \ranksecond{0.480} & 0.561 & 4.26 & \ranksecond{3.58} & 0.881 & \ranksecond{11.9} & \ranksecond{~~6.2} & \rankbest{0.166} & \rankbest{1.02} & \ranksecond{0.494} & \ranksecond{0.414} \\
        \textbf{Ours} – Trellis.2~\cite{xiang2026trellis2} & 100.0 & \rankbest{0.740} & \rankbest{0.707} & \rankbest{0.648} & \rankbest{1.98} & \rankbest{2.07} & \rankbest{0.962} & \rankbest{10.2} & \rankbest{~~2.5} & \ranksecond{0.190} & \ranksecond{1.10} & \rankbest{0.635} & \rankbest{0.593} \\
        \bottomrule
    \end{tabular}}
\end{table*}

\begin{figure*}[t]
    \centering
     \vspace{-1em}
    \includegraphics[width=\linewidth]{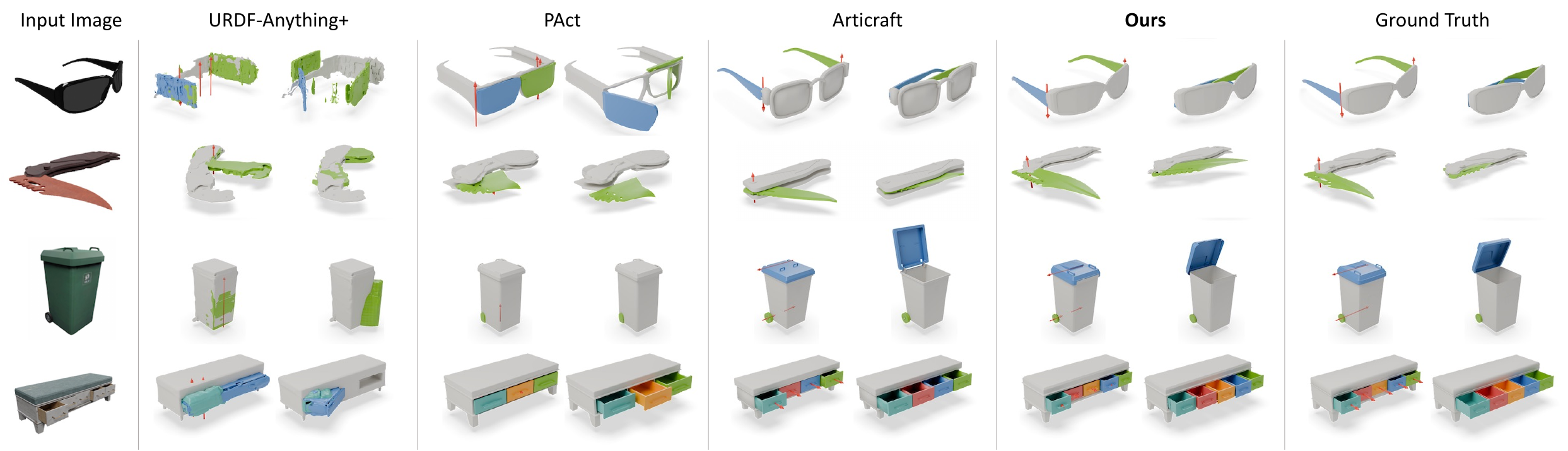}
    \vspace{-1.5em}
    \caption{\textbf{Qualitative comparison} on single image input. 
    The native generators are limited in both geometric fidelity and motion accuracy, \eg, URDF-Anything+ incorrectly factorizes the parts, and PAct models better geometry but often fails to articulate the parts plausibly. Articraft models the joints well, but its geometry can be misaligned with the input, \eg, missing a drawer in the last row. Overall, ArticuLatent (ours) reconstructs both the shape and the articulation more accurately.
    }
    \vspace{-0.5em}
    \label{fig:qualitative-image}
\end{figure*}

\subsection{Articulating Given Meshes}
\label{sec:main}

\paragraph{Synthetic meshes.}
\Cref{tab:main-mesh} compares the articulators on synthetic meshes.
Without kinematic prompts, part matching measures how well each method
discovers the moving parts, and the segmentation and motion metrics how
precisely it recovers them. ArticuLatent matches Instruct-Particulate (IP) in
part precision but leads in segmentation and joint accuracy, most clearly in
where a part separates and where its axis lies. Articulate AnyMesh, which
segments rendered 2D views, has the lowest recall. With oracle kinematic prompts, both methods receive the same
inputs, apart from the part names given to IP, which isolates the articulator.
The gap then widens, and ArticuLatent with the VLM's prompts is already more
precise than IP with ground-truth ones. Our own drop without prompts coincides
with the parts the VLM fails to click, so a stronger agent should translate
directly into better articulation.
Qualitative comparison can be found in \cref{fig:qualitative}.

\paragraph{Real scans.}
Scanned meshes are usually noisy and incomplete, and none of the methods,
including ours, was trained on scans.
\cref{tab:real-scans} evaluates every method on ARCTIC and AKB-48 scans.
With ground-truth prompts, which isolate the articulator, our
segmentation stays at its synthetic level, and our lead over baselines holds on all other metrics as well. 
With agentic prompts, ArticuLatent stays close and consistently accurate to its GT-prompted
results, while Instruct-Particulate degrades when given GT
prompts, suggesting the more joints
it matches, the more errors it makes. Staged reasoning methods, where the agent specifies the
structure as prompts, clearly outperform
Particulate direct prediction of the full
articulation. The low LE of Articulate AnyMesh comes from missing more than
half of the joints.

\subsection{Articulating Objects from a Single Image}
\label{sec:image}

Since ArticuLatent accepts any static mesh, pairing it with an image-to-3D
generator yields a single-image pipeline, and here we choose  TRELLIS.2~\cite{xiang2026trellis2} for demonstration. \Cref{tab:main-image} compares this
pipeline with state-of-the-art articulated generators that condition on a single-view image. ArticuLatent
outperforms the native articulated generators on every metric. These generators learn articulated part distribution from limited training data, so their joint geometry and motion reasoning degrade more on out-of-distribution objects. 
ArticuLatent is also better than the agentic Articraft on geometries and  most motion metrics, while Articraft is better in the ArticulateArena metrics, indicating better motion range given comparable joint axis direction. 
\Cref{fig:qualitative-image} shows several generated examples. 
Supplementary shows more comparisons for articulators~\cite{qiu2025articulateanymesh,li2026particulate,li2026instructparticulate}, including
the Astra agent itself, on the same generated meshes.

\subsection{Ablation Studies}
\label{sec:ablations}

\paragraph{Frozen feature and decoder design.} 
ArticuLatent pairs a frozen generator feature with our decoders.
\Cref{tab:ablations} ablates the contribution of each, changing one component at a time. 
Here we report the key metrics on the synthetic test split.
In this ablation, we exclude the label upsampler module to isolate the decoder's effect, and all parts are evaluated in a one-to-one mapping with the prompts so no Hungarian matching is applied.
The first two rows share the PartField~\cite{liu2025partfield} feature and differ only in the decoder design.
Despite about 8$\times$ less training data than the released Instruct-Particulate model, our decoders are better on every metric.
With our decoders held fixed, the
last three rows compare frozen features on the same active voxels, under the
same training recipe. 
Both TRELLIS.2 VAE and flow features outperform PartField, the discriminative part feature used in prior work~\cite{li2026particulate,li2026instructparticulate}.
Flow features further improve upon the VAE latent it starts from, showing the additional benefit of generative feature beyond VAE latents alone.
Overall, our decoder and the choice of flow feature contribute separately, and together account for the full gain from the first row to the last.

\begin{table}[t]
    \centering
    \small
    \caption{\textbf{Ablation of the feature and the decoders.} 
    rows): 
    With PartField~\cite{liu2025partfield} features fixed, the first two rows compare our decoders with those of
    Instruct-Particulate~\cite{li2026instructparticulate} (IP). ($^*$We use the released
    IP model trained on 150K objects.)
    With our decoders fixed, the bottom two rows compare the choice of frozen feature sampled on the active voxels. Both design choices are critical for achieving the best performance (last row).}
    \vspace{-0.5em}
    \label{tab:ablations}
    \resizebox{\linewidth}{!}{%
    \begin{tabular}{lcccc}
        \toprule
        Frozen feature & Decoder & $\text{mIoU}_{\text{surf}}\uparrow$ & AE ($^\circ$)$\downarrow$ & LE (cm)$\downarrow$ \\
        \midrule
        PartField & IP$^*$ & 0.710 & 12.9 & 4.89 \\
        PartField & Ours & 0.804 & 11.1 & 1.91 \\
        TRELLIS.2 shape VAE  & Ours & 0.845 & ~9.6 & 1.67 \\
        \textbf{TRELLIS.2 shape flow} & \textbf{Ours} & \textbf{0.888} & \textbf{~6.5} & \textbf{1.05} \\
        \bottomrule
    \end{tabular}}
    \vspace{-0.5em}
\end{table}

\paragraph{Part label upsampler.}
The part segmentation is predicted at $64^3$, and the label upsampler is meant to
refine the labeling at $256^3$ by correcting the mislabels and enhancing part-boundary regions where low resolution is ambiguous. 
In \cref{tab:upsampler}, we evaluate our module prediction
at $256^3$ compared to the directly uplifted labels from segmentor at $64^3$, on all voxels, on voxels at
part boundaries, and on the final mesh, on the synthetic test split with ground-truth prompts.
Our trained upsampler improves every measure, and we observe that most of the gain lies at
part boundaries, exactly where a $64^3$ cell span two parts.

\paragraph{Data efficiency.}
\cref{tab:data-scale} studies how ArticuLatent scales with training data. 
We train it on
three nested sets and evaluate on the held-out Lightwheel dataset. 
The 2.1K set is shared with both Particulate and
IP, the 13.4K set covers all the articulated assets used by IP, and the full 18.1K set further adds Artiverse. First,
ArticuLatent is data-efficient. Trained on the same data scale, we clearly
outperform Particulate, and using about 11$\times$
less data than IP, we already surpass it on most metrics.
We attribute this to the powerful pretrained generator with the feature encoding
the shape at hand, so that the scarce articulated data focus on articulation learning
rather than the shape encoding from scratch. Second, ArticuLatent scales well with data
diversity. Artiverse, curated from many repositories, is the smallest
addition, yet it brings the largest gain, 
suggesting that our model readily benefits from more varied categories and mesh modeling.

\begin{table}[t]
    \centering
    \small
    \setlength{\tabcolsep}{3pt}
    \caption{\textbf{Performance vs.\ training data scale.} We ablate our model trained on three nested sets of data, compared with the baselines trained with shared data, evaluated on the held-out Lightwheel dataset~\cite{lightwheel2025simready}.
    Instruct-Particulate (IP) and ours receive oracle prompts, while Particulate takes no prompts. 
    }
    \vspace{-0.5em}
    \label{tab:data-scale}
    \resizebox{\linewidth}{!}{%
    \begin{tabular}{l r cc c cccc}
        \toprule
        & & \multicolumn{2}{c}{Part matching} & Seg.
        & \multicolumn{4}{c}{Motion joint} \\
        \cmidrule(lr){3-4}\cmidrule(lr){5-5}\cmidrule(lr){6-9}
        Method & Data & Prec.$\uparrow$ & Rec.$\uparrow$ & $\text{mIoU}_{\text{surf}}\uparrow$ & AE ($^\circ$)$\downarrow$ & LE (cm)$\downarrow$ & E$_\alpha^\varphi$$\downarrow$ & E$_\alpha^{\varphi,\text{tree}}$$\downarrow$ \\
        \midrule
        Particulate~\cite{li2026particulate} & ~~~~2.1K & 0.621 & 0.440 & 0.404 & \textbf{16.7} & 3.96 & 0.315 & 1.44 \\
        Ours & ~~~~2.1K & \textbf{0.802} & \textbf{0.763} & \textbf{0.636} & 24.2 & \textbf{3.29} & \textbf{0.262} & \textbf{1.20} \\        
        \midrule
        IP~\cite{li2026instructparticulate} & 150.0K & 0.870 & 0.821 & 0.640 & \underline{12.9} & 3.65 & 0.276 & 1.24 \\
        Ours & ~~13.4K & \textbf{0.965} & \textbf{0.918} & \underline{0.849} & 13.6 & \underline{1.94} & \textbf{0.207} & \textbf{0.86} \\
        Ours & ~~18.1K & \textbf{0.988} & \textbf{0.940} & \textbf{0.881} & \textbf{12.0} & \textbf{1.09} & \underline{0.216} & \underline{0.92} \\
        \bottomrule
    \end{tabular}}
   
\end{table}

\begin{table}[t]
    \centering
    \small
    \caption{\textbf{Effectiveness of the voxel label upsampler}, evaluated at
    $256^3$ resolution voxels and their projection onto mesh surface. The first row uplifts
    predicted labels from our $64^3$ segmentor directly; the second row predicts labels from our trained upsampler on top of the segmentor at $64^3$. Boundary mIoU
    is computed on voxels with mixed labels at the part boundaries.
    }
    \vspace{-0.5em}
    \label{tab:upsampler}
    \resizebox{\linewidth}{!}{%
    \begin{tabular}{lccc}
        \toprule
        $256^3$ labels from $64^3$ & $\text{mIoU}_{\text{voxel}}\uparrow$ & 
        Boundary $\text{mIoU}_{\text{voxel}}\uparrow$ & $\text{mIoU}_{\text{surf}}\uparrow$ \\
        \midrule
        direct uplift & 0.827 & 0.373 & 0.888 \\
        \textbf{w/ our upsampler} & 
        \textbf{0.878} & \textbf{0.635} & \textbf{0.906} \\
        \bottomrule
    \end{tabular}}
    \vspace{-0.5em}
\end{table}

\section{Conclusion}
\label{sec:conclusion}
We presented ArticuLatent, a data-efficient framework for generalizable 3D articulation that pairs kinematic prompting with fine-grained geometric decoding in the frozen latent space of TRELLIS.2~\cite{xiang2026trellis2}.
Using only 12\% of the training data required by prior state-of-the-art, ArticuLatent excels on both synthetic meshes and real scans, outperforming native articulated generators when paired with strong 3D generative models for static mesh initialization.

\paragraph{Limitations and future work.}
Despite these gains, our method remains constrained by dataset coverage, particularly for complex multi-DoF mechanisms. 
Kinematic prompting provides structural guidance but introduces an extra inference stage, and errors in part discovery or joint types propagate to the decoded articulation. 
A single static configuration may not uniquely determine the underlying mechanism or its motion limits.
Future work could use articulation feedback to refine prompts and validate structural hypotheses against geometric evidence.

{
    \small
    \bibliographystyle{ieeenat_fullname}
    \bibliography{main}
}

\clearpage
\setcounter{page}{1}
\maketitlesupplementary

\section{Implementation Details}
\label{sec:supp-impl}

\subsection{Segmentation Decoder}
\label{sec:supp-seg}

The segmentation decoder is deliberately light, which has 34.98\,M trainable parameters in total. As the
frozen shape flow already encodes much of the part structure, the decoder
only has to read it out for the clicked parts. We detail its blocks,
positional encoding, and training objective below.

\paragraph{Network architecture.} Each of the four blocks is a two-way transformer
block of width 512 with 8 heads, an MLP ratio of 4 (tanh-GELU~\cite{hendrycks2016gelu}),
pre-normalization, and QK-RMS normalization~\cite{dehghani2023scaling}. Within a block, the voxels and
the queries inform each other in a fixed order. Voxel self-attention first
gathers shape context, and query self-attention lets the clicked parts and the
remainder compete for territory. Query-to-voxel cross-attention, followed by a
query MLP, then collects the evidence of each part, and voxel-to-query
cross-attention, followed by a voxel MLP, returns it to the voxels. Attention
is dense within an object, so every voxel can attend to every part.

\paragraph{Positional encoding.} Voxels and queries share the 3D rotary
embedding~\cite{su2024roformer} of TRELLIS.2~\cite{xiang2026trellis2}, applied to integer coordinates on the $64^3$ grid.
With head dimension 64, each axis receives 10 frequencies $10000^{-i/10}$,
and the two remaining rotation pairs are left as identity. A query takes the
phase of its clicked voxel, so its attention to a voxel depends on where the
two lie relative to each other. The remainder has no location and takes the
identity phase. \Cref{sec:supp-tap-rope} shows that this relative encoding is
critical for segmentation.

\paragraph{Output and loss.} Voxel and query embeddings are projected to 256
channels and $\ell_2$-normalized, so each logit is a cosine similarity scaled
by a learned temperature $\exp(\sigma)$, initialized at 10 and clamped at 100.
Parts vary widely in size, and a per-voxel loss would let a cabinet body
outweigh its handle. We therefore balance the loss across classes: the
softmax focal loss~\cite{lin2017focal} ($\gamma{=}2$) is summed over the voxels of each class,
divided by that class's target mass, and averaged over the active classes,
including the remainder. A soft Dice loss~\cite{milletari2016vnet} with weight 1 over the prompted
classes, averaged per pose, further rewards complete masks regardless of part
size. 

\subsection{Motion Decoder}
\label{sec:supp-joint}

The motion decoder reads the same voxels as the
segmentation decoder but asks a different question:
how each pair of connected parts moves relative to the other. We describe how its tokens are formed
and updated, how the joint parameters are read out, and how the dense voxel
head turns per-voxel predictions into a joint location.

\paragraph{Network architecture.} The voxel tokens combine what the
segmentation decoder knows about parts with the local geometry of the shape
flow. Each is $\mathrm{LN}(\mathbf{v})+\mathrm{Linear}(\mathrm{LN}(\mathbf{f}))$,
where $\mathbf{v}$ is the segmentation decoder's output embedding and
$\mathbf{f}$ the 1536-channel block-15 feature. The projection is initialized
to unit-RMS output, so both terms start at the same scale and neither
dominates early training. 
The connected parts of a joint are represented as learnable part tokens, and the joint itself is represented as a learnable joint token. At the start of every block, the anchors (i.e., the prompt voxel tokens) are added to the part
tokens through $\mathrm{Linear}(\mathrm{LN}(\cdot))$, which keeps each token
tied to its part while it gathers evidence. One self-attention with rotary
position embeddings then runs over all part tokens and voxel tokens and updates the
voxels residually with a skip connection.
A second self-attention runs among the joint token and part
tokens, and MLPs update each type of tokens. The last block has no
part-token MLP, as only the joint token is read out for joint parameters.

\paragraph{Outputs.} All quantities live in the normalized TRELLIS.2 cube
$[-0.5,0.5]^3$. Since the direction is defined only up to sign, the decoder
regresses the six unique entries of $\mathbf{d}\mathbf{d}^\top$ instead of
$\mathbf{d}$ itself. It also regresses a point $\mathbf{p}$, and the pivot
$\mathbf{q}=\mathbf{p}-(\mathbf{p}^\top\mathbf{d})\mathbf{d}$ is the axis point
closest to the origin. The half range $h=\mathrm{softplus}(\cdot)$ is
positive by construction, and the position of the observed state,
$\rho=\mathrm{clip}(\langle\mathbf{d},\vec{\rho}\rangle,-1,1)$, is read from a
predicted vector $\vec{\rho}$ so that it flips together with $\mathbf{d}$.
Screw joints additionally regress a pitch.

\paragraph{Dense head for joint pivot.} The head reads only the voxel tokens of the
child part, the part that moves about the axis; in training they are weighted
by ground-truth membership. Its axis-tube classifier predicts,
for each voxel, the probability $p_i$ that it lies within the tube of radius
$R{=}0.05$ around the axis (about 3 voxels), and its offset head
regresses each voxel's vector to the axis.

\paragraph{Joint location decoding.}
\label{sec:supp-location-decoding} At test time, the dense predictions are
reduced to one pivot by voting. The child voxels are those of the predicted
mask, and each voxel $i$ casts a projected point $\mathbf{x}_i+\mathbf{o}_i$,
its center plus the regressed offset, with tube probability $p_i$. The pivot
is the coordinate-wise median of the projected points over the voxels with
$p_i>0.5$; if there is none, over those with $p_i>0.1$; and if there is still
none, the pivot regressed from the joint token. The chosen point is then moved
along the predicted axis to its point closest to the origin. Prismatic joints
have no pivot and are not decoded this way.

\paragraph{Losses.} Every regressed quantity, $\mathbf{q}$,
$\mathbf{d}\mathbf{d}^\top$, $h$, $\vec{\rho}$, and the pitch, takes a smooth
$\ell_1$ loss with weight 1. Tube voxels are a small fraction of the child
part, so the tube classifier takes a focal loss ($\gamma{=}2$,
$\alpha{=}0.25$). The offsets take a smooth $\ell_1$ loss inside the tube,
normalized by $R$. A last term with weight 0.01 penalizes the root-mean-square
distance from the offset-corrected tube voxels to the regressed line, tying
the dense votes to the axis of the joint token. The decoder has 33\,M
trainable parameters.

\subsection{Label Upsampler}
\label{sec:supp-upsampler}

The upsampler refines the $64^3$ labels to $256^3$
without running the decoders at high resolution. It borrows what it needs from
two frozen networks, part identity from the segmentation decoder and fine
geometry from the SC-VAE decoder, and learns only a small correction at each
subdivision.

\paragraph{Inputs.} The frozen segmentation decoder provides the voxel
embeddings, the $64^3$ logits, the normalized queries, and the logit scale,
which together define the coarse labels and the space in which a cell is
scored against the parts. The frozen SC-VAE shape decoder provides the
subdivisions for $64{\to}128$ and $128{\to}256$, which decide which cells exist
at each scale, and its features before each up-block (1024, 512, and 256
channels), each projected to 64 channels.

\paragraph{Network architecture.} Each of the two stages turns a parent cell into its
children in three steps. A linear layer expands the parent into its 8
children, a zero-initialized residual MLP fuses each child with the decoder
feature of its scale, and a $3^3$ submanifold sparse convolution~\cite{graham2018submanifold} adds
neighbourhood context. Each child then inherits its parent's logits plus a
residual
$\boldsymbol{\delta} = (1 + \Delta g)\,\mathbf{a} + \beta \log \boldsymbol{\pi}
+ \mathrm{MLP}(\mathbf{c})$, where $\mathbf{a}$ scores the child feature
against the part queries, $\boldsymbol{\pi}$ is the parent's distribution, and
$\mathbf{c}$ describes how confident the parent is through its margin,
entropy, and gap to the best class, computed from detached logits. The gate
$(\Delta g, \beta)$ comes from a zero-initialized linear layer, so
$\boldsymbol{\delta}=0$ at initialization and training starts exactly from the
coarse labels.
The upsampler has 0.63\,M trainable parameters.

\begin{figure}[t]
    \centering
    \includegraphics[width=\linewidth]{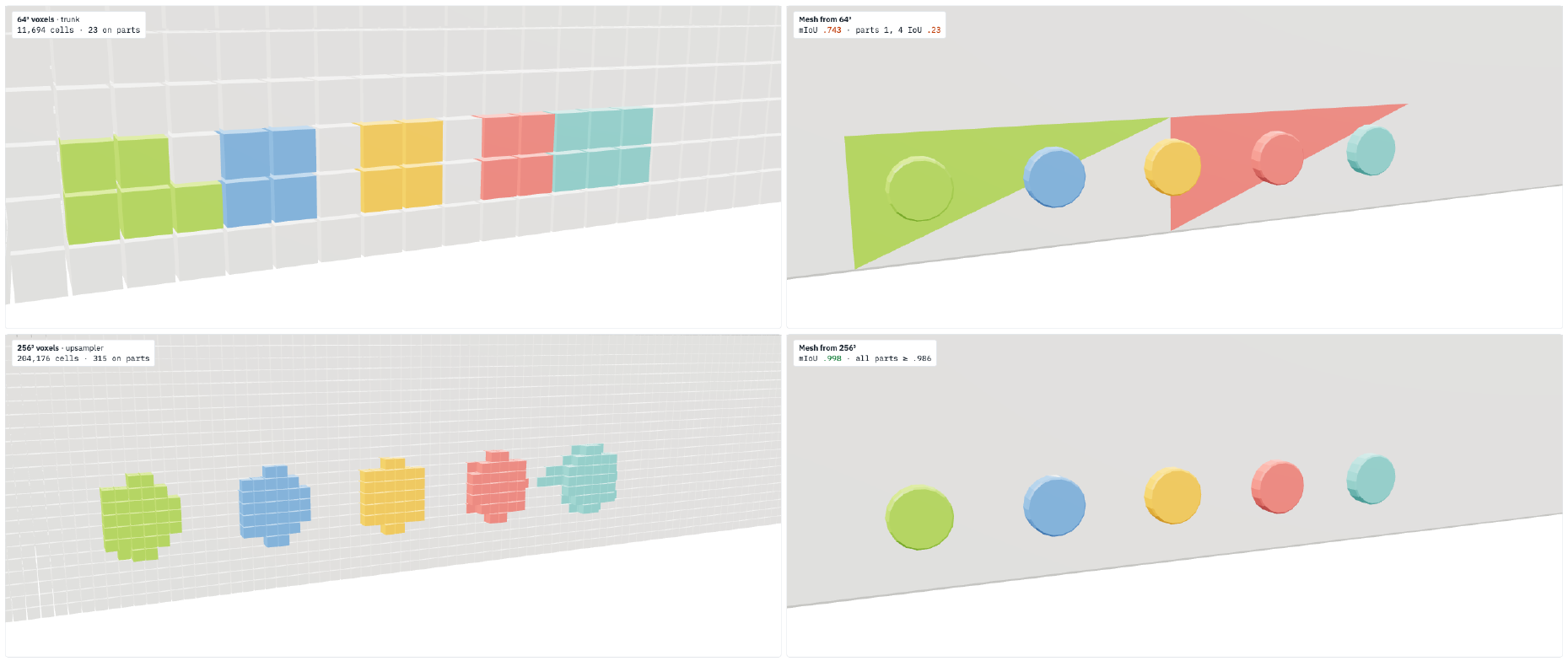}
    \caption{\textbf{Finer labels give a more precise mesh
    segmentation.} Example shows cluttered small buttons on the control panel of a range hood, each an
    articulated part. Left: part labels on the voxels. Right: the labels projected
    onto the mesh, where each face takes the area-weighted vote of the voxels
    it covers. Top: at $64^3$ resolution, a button spans only a few cells, and these 23
    cells also hold the panel surface around the buttons, so the votes of two
    large panel faces tip toward the buttons. Bottom: our learned upsampler refines the labels on voxels at
    $256^3$ that follow the outline of each button, so misclassified triangles get corrected.}
    \label{fig:supp-upsampler-example}
\end{figure}

\paragraph{Supervision.} The targets are recomputed from the
posed mesh at $1024^3$ rather than inherited from the coarse grid, so they
contain the boundaries that the $64^3$ labels cannot express. The $256^3$
output takes the class-balanced focal and Dice losses of the segmentation
decoder, and the $128^3$ output the same losses at weight 0.3. When projecting
to the mesh, we refine only the $64^3$ cells whose children disagree with each
other or with the parent, since the remaining cells carry a single label
anyway, and each face blends the area-weighted fine probabilities with the
coarse ones.
The largest gain is at the part boundary regions as shown in the ablation study in the main manuscript. In \cref{fig:supp-upsampler-example}, we visualize an example where small parts are cluttered on a larger
surface, such as the buttons on a control panel of a range hood. There, a $64^3$ cell
can span the boundary between a part and the surface around it but carries a
single label. As each face takes the area-weighted vote of the cells it
covers, the share of the face inside such cells can tip its label, and a
large face of a coarse mesh then mislabels a large area at once. Refining the
labels at $256^3$ separates the part from its surroundings before the
projection (\cref{fig:supp-upsampler-example}).

\paragraph{Mesh projection.} No connected-component information is leveraged for the mesh projection process when reporting the metrics across all methods.
As the sub-meshing can largely align with the articulated part boundary in the evaluation datasets, it would be a leakage of the ground-truth partition to allow such post-processing, which departs from the real practical usage of the methods.

\subsection{Training}
\label{sec:supp-training}

All networks are trained on the same data with the same click sampling strategy.
The segmentation and motion decoders are trained end-to-end, and the upsampler afterwards on top of
the frozen segmentation decoder.

\paragraph{Data.} Our training set consists of 18.1K objects from
PartNet-Mobility~\cite{xiang2020sapien} (12\%), GRScenes~\cite{wang2024grutopia} (9\%), Articraft~\cite{zhou2026articraft} (53\%), and the
Artiverse~\cite{iliash2026artiverse} train split (26\%), with 603 held-out objects from these sources for the validation set. The training data covers 1-DoF joints in \texttt{revolute}, \texttt{prismatic}, \texttt{continuous}, and \texttt{screw} joints. The parts connected by a \texttt{free} joint are also segmented but have no motion supervision, as there are no specific articulation constraints. We merged the link connected by a \texttt{fixed} type to its parent link for consistency.

\paragraph{Pose sampling.} An input may show an object in any state, so each
object is posed offline in up to 12 states. The rest pose sets every bounded
joint to its lower limit and every unbounded one to zero. For the articulated
poses, the range of each joint is split into four quartiles, and one
normalized state is drawn inside each randomly; continuous joints span the full turn
$[-\pi,\pi]$. Every combination of these per-joint states is a candidate
pose, and at most 11 of them are kept, chosen uniformly when there are more.
A pose whose non-adjacent parts still collide after up to 8 resamplings is
discarded. In each epoch, an object contributes its rest pose and articulated
poses drawn anew from this set, one for the segmentation and motion decoders and up to three for the
upsampler.

\begin{figure}[t]
    \centering
    \includegraphics[width=\linewidth]{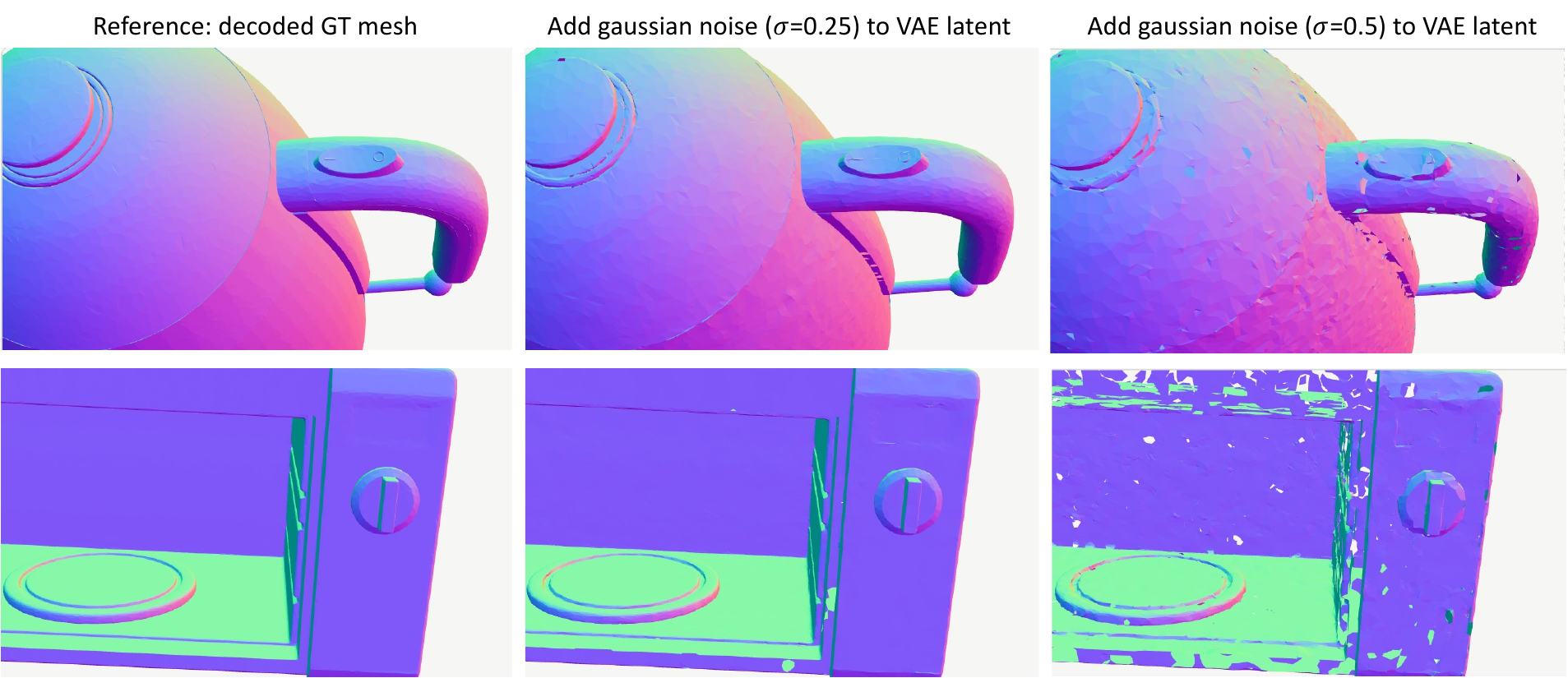}
    \vspace{-0.5em}
    \caption{\textbf{Gaussian noise augmentation.} Meshes decoded
    from the shape latent of two training objects (left), and from the same
    latent perturbed by white noise with a standard deviation of 0.25 and 0.5
    relative to that of the latent; 0.5 is the largest value we sample. The
    noise roughens surfaces and scatters holes and floating fragments,
    designed to resemble and simulate the artifacts of generated meshes and scans in real practice.}
    \label{fig:supp-noise-aug}
\end{figure}

\paragraph{Augmentation.} We apply two augmentation strategy to narrow the gap between our clean,
canonically oriented training meshes and casually oriented generated meshes or real scans
(\cref{sec:supp-augmentation}). \emph{Rotation} turns a rest-pose object
about the vertical axis by an angle drawn uniformly from $\{0^\circ,
\pm45^\circ, \pm90^\circ, 180^\circ\}$ and re-encodes the rotated mesh with
the SC-VAE, so the decoders see the latent of the rotated geometry rather than
a rotated copy of the canonical latent; part labels, axes, and pivots are
rotated with it. Since encoding is costly, the rotated latents are computed
once before training. The rotation probability per training step ramps
up linearly from 0 to 1 over the first 10 epochs with $0^\circ$ as one of the
six angles.
\emph{Gaussian noise} then perturbs the shape latent of each object,
independently with probability \agenttext{0.5},
as $\mathbf{z} + \sigma s\,\boldsymbol{\epsilon}$ with
$\boldsymbol{\epsilon} \sim \mathcal{N}(\mathbf{0}, \mathbf{I})$, $s$ the
standard deviation of the shape latent over the training set, and $\sigma
\sim \mathcal{U}[0.1, 0.5]$ (\cref{fig:supp-noise-aug}). It is applied on
the GPU during training only, leaves the targets unchanged, and is never used
at test time.

\begin{figure*}[t]
    \centering
    \fbox{\begin{minipage}{0.96\linewidth}\footnotesize\setlength{\parindent}{0pt}\setlength{\parskip}{0.5em}
Infer the rigid-link kinematic structure of the single textured object in
\texttt{/input/object.glb}. The object is in canonical TRELLIS coordinates,
approximately \texttt{{[}-0.5, 0.5{]}}, with $+Z$ up and $-Y$ front. Its scene hierarchy,
names, and metadata have been removed; material and texture appearance are
preserved.

Explore the object in whatever way is most useful. You may inspect the GLB,
write and run geometry scripts, use the installed mesh libraries, create your
own renders, or call \texttt{render\_view} with freely chosen perspective camera
parameters. The canonical front-left suggestion is azimuth $-45$$^\circ$,
elevation 20$^\circ$, horizontal FOV 55$^\circ$, zoom 1, and an automatic
target, but it is only a convenient starting point. Choose other global or
targeted views whenever they help you understand the object.

Return the designated static support root and every rigid part that can move
independently relative to its parent. Collapse fixed attachments into the link
that carries them; never emit a \texttt{fixed} joint. Appearance and object semantics
may suggest hypotheses, but the final decomposition should be supported by
geometry and mechanical evidence.

Be alert to common articulation mistakes. Repeated doors, drawers, buttons,
knobs, switches, sliders, and piano or keyboard keys may be distinct moving
instances, while handles, trim, glass, and decorations often move rigidly with
a larger carrier. Do not merge independently moving repeated instances or
duplicate one instance after seeing it from multiple views. Mechanisms may be
nested: a moving part's parent is the moving carrier on which its joint is
physically mounted, not automatically the static root. Distinguish bounded
rotation from continuous rotation, linear translation, and unconstrained free motion using the visible mechanism
rather than shape alone.

Give every moving link one \texttt{{[}x,y,z{]}} point on the actual mesh surface that
belongs to that exact intended instance. Prefer a representative central
region with clearance from seams, contacts, thin edges, and neighboring
instances. Computing an interior point of a real triangle, such as its
centroid, is safer than visually estimating an off-surface coordinate. Include
the explicit static root with \texttt{surface\_point=null}.

Build one connected acyclic tree rooted at the static base. Every moving link
has exactly one incoming joint classified as one of \texttt{free}, \texttt{revolute},
\texttt{continuous}, or \texttt{prismatic}. Submit the complete
answer once with \texttt{submit\_articulation}; return no prose as the final answer.
    \end{minipage}}
    \caption{\textbf{Agent kinematic reasoning prompt.} The instruction given to GPT-6
    Astra (low reasoning effort) to specify the kinematic structure of an
    object. The agent works in a sandbox holding the textured mesh, with at most
    30 steps, 15 commands, and 6 images, and returns the tree, the joint types,
    and one surface click per moving part through a structured tool call.}
    \label{fig:supp-agent-prompt}
\end{figure*}

\paragraph{Clicks.} A click anchors exactly one part. In training, each
link receives one click, sampled from its voxels with membership at
least $1-3\times10^{-3}$, \ie, voxels not shared with another part. At
inference time, the click is the link's medoid among part voxels under oracle setting or chosen by the agent by point clicking for the full inference pipeline. 

\paragraph{Optimization.} All stages use AdamW~\cite{loshchilov2019adamw} (learning rate $10^{-4}$,
weight decay 0.01), bf16 mixed precision, and token-packed batches, which
place objects of different sizes in one sequence. The two decoders are
trained jointly from scratch for $22k$ steps with cosine decay to
$10^{-6}$ and gradient clipping 1.0. Each of the 16 L40S GPUs, covers 4M tokens per step. The
checkpoint is selected on validation by a weighted score of voxel mIoU,
axis angle error, and the tube's median distance to the axis, so that
segmentation and motion are selected together. The upsampler is then trained
on the frozen segmentation decoder with 4 warmup epochs and cosine decay, on
16 L40S GPUs, and selected on $256^3$ voxel
mIoU.

\subsection{Agentic Kinematic Reasoning}
\label{sec:supp-agent}

Without ground-truth prompts, the kinematic prompt of ArticuLatent comes from
a VLM agent, both on given meshes and on the meshes
generated from images. \Cref{fig:supp-agent-prompt} gives its full
instruction.

\paragraph{Model and environment.} The agent is GPT-6 Astra~\cite{openai2026gpt6astra} at low reasoning
effort. It works in a sandbox that holds the textured mesh in the canonical
frame, with names, scene hierarchy, and metadata removed. Every turn must call
a tool: it can read and write files, run commands such as geometry scripts with
the installed mesh libraries, render the mesh from a perspective camera of its
choice, and view an image. A case is limited to 30 turns, 15 commands, and 6
images, rendered or viewed.

\paragraph{Output.} The agent submits its answer once through a structured
tool call: a static root and every moving link, each with one incoming joint
whose type is one of free, revolute, continuous, screw, prismatic, or
cylindrical, its parent, and one point on the mesh surface of that link.
Fixed attachments are merged into the link that carries them. A submission
that fails validation, such as a moving link without a surface point, is
returned with the error, and a case fails after three invalid submissions.

\paragraph{Instruction.} The prompt asks the agent to support each part by
geometric and mechanical evidence rather than by appearance alone, and names
the common mistakes: merging repeated instances that move independently, such
as drawers or keys, or counting one instance twice across views; attaching a
nested part to the static root instead of to its moving carrier; and confusing
bounded with continuous rotation. It also asks for a point inside a real
triangle, away from seams and neighboring parts, since a point on a boundary
can fall on the wrong part.

\paragraph{From answer to prompt.} The agent does not click in an image. The
mesh it receives is already in the normalized TRELLIS.2 frame, the frame of
the voxels, so it reports each point directly as 3D coordinates, for instance, as the
instruction suggests, the centroid of a triangle chosen with a geometry
script. The
submission checks only that every moving link has a finite point, so a point
may lie slightly off the surface. Each point then becomes the click of its
link on the $64^3$ grid: the occupied voxel that contains the point, or else
the nearest occupied voxel by center distance. When two points would land on
the same voxel, the links are matched to distinct voxels among their 64
nearest ones, so every link keeps its own click. The static root is never
clicked and becomes the remainder. Joints whose parent is the root attach to
the static base, and a joint that would close a cycle is re-attached to it as
well. A link whose joint type the motion decoder does not support, such as
\texttt{free}, keeps its click and is segmented, but receives no joint.

\section{Evaluation Protocol}
\label{sec:supp-eval}

\paragraph{Test splits.} The synthetic split has 964 objects (Artiverse~\cite{iliash2026artiverse} 652,
Lightwheel~\cite{lightwheel2025simready} 238, PartNet-Mobility~\cite{xiang2020sapien} 74), and all objects are with 1-DoF
joints. Each object is presented in two poses. In the rest pose, every bounded joint is at its lower limit and every
continuous joint at zero. In the articulated pose sampled, all joints move at once to a random pose,
each to a deterministic, hash-seeded state. Every method sees the same 1{,}928 object poses.

\paragraph{Object orientation.} The objects in the synthetic split are rotated into a shared coordinate frame by dataset convention
($+Z$ up, front along $-Y$), centered on its one-meter bounding box, and scaled so that
its longest side is one. For AKB-48 objects, the original paper claimed that the data has been aligned within each category, so we only align the coordinate frame to our convention in a per-category manner. For ARCTIC objects, we manually align the 11 objects to our convention.

\paragraph{Mesh-input metrics.} Fixed links are merged into their nearest
moving ancestor. Predicted and ground-truth moving parts are matched by a
Hungarian assignment~\cite{kuhn1955hungarian} on area-weighted surface IoU, and a pair with positive
IoU is a match. mIoU averages over all ground-truth moving parts and the base,
with zero for unmatched parts. CD$_\text{part}$ uses 10k area-uniform samples
per side. CD$_\text{part}$ and the joint metrics use matched pairs only, and a
method that returns nothing for an object pose predicts no parts. We average
over parts within an object pose and then over object poses.

\paragraph{Image-input metrics.} Each method's output is rotated once into
the shared convention by a fixed, method-specific rotation and normalized like
the ground truth, without per-object registration. Parts, including the base,
are matched by Hungarian assignment on gIoU$_\text{bbox}$, and a pair is a
match when gIoU$_\text{bbox}\geq 0$. CD$_\text{object}$ compares the whole
surfaces with 10k samples per side.

\paragraph{Joint metrics.} Joint angular error (AE) ignores the axis sign, so it lies in
$[0^\circ,90^\circ]$, and location error (LE) is the distance between the two axis lines for
non-prismatic joints. Angles are in degrees. E$_\alpha^\varphi$ follows
ArticulateArena~\cite{he2026articulatearena}: each joint is a unit twist whose
endpoints are its limits relative to the input pose, compactified by
$\varphi(z)=\tanh(\|z\|_\alpha/\kappa)\,z/\|z\|_\alpha$ with $\alpha=1$ and
$\kappa=\pi$, and the distance is invariant to swapping the endpoints.
E$_\alpha^{\varphi,\text{tree}}$ is a tree edit distance with
E$_\alpha^\varphi$ as the substitution cost, where a missing or spurious joint
costs its distance to a fixed joint. Joints that are neither bounded single-DoF
nor continuous are matched but excluded from the ArticulateArena metrics.

\begin{table*}[t]
    \centering
    \small
    \setlength{\tabcolsep}{3.5pt}
    \caption{\textbf{Articulators on generated meshes.} Every method
    articulates the same set of meshes generated from TRELLIS.2~\cite{xiang2026trellis2} Each method runs its proposed pipeline end-to-end, and Instruct-Particulate and ours share the same kinematic prompt reasoned with GPT-6 Astra. As a reference for the performance of the frontier agentic model, we also ask GPT-6 Astra to articulate the mesh directly with the prompt in \cref{fig:supp-direct-prompt}. Valid\% is the fraction of objects for which a method produces a
    prediction.}
    \vspace{-0.5em}
    \label{tab:articulators-image}
    \resizebox{0.9\linewidth}{!}{%
    \begin{tabular}{l c cc cc ccccc cc}
        \toprule
        & & \multicolumn{2}{c}{Part matching} & \multicolumn{2}{c}{Geometry}
        & \multicolumn{5}{c}{Motion Joint} & \multicolumn{2}{c}{Graph edge} \\
        \cmidrule(lr){3-4}\cmidrule(lr){5-6}\cmidrule(lr){7-11}\cmidrule(lr){12-13}
        Articulator & Valid\%$\uparrow$ & Prec.$\uparrow$ & Rec.$\uparrow$ & gIoU$_\text{bbox}$$\uparrow$ & CD$_\text{part}$$\downarrow$ & Type acc.$\uparrow$ & AE ($^\circ$)$\downarrow$ & LE (cm)$\downarrow$ & E$_\alpha^\varphi$$\downarrow$ & E$_\alpha^{\varphi,\text{tree}}$$\downarrow$ & Prec.$\uparrow$ & Rec.$\uparrow$ \\
        \midrule
        Articulate AnyMesh~\cite{qiu2025articulateanymesh} & 84.1 & 0.507 & 0.405 & 0.605 & 3.00 & 0.953 & 27.7 & 8.37 & 0.836 & 1.64 & 0.306 & 0.253 \\
        Particulate~\cite{li2026particulate} & 100.0 & 0.660 & 0.574 & 0.598 & 2.75 & 0.883 & 13.3 & 4.59 & 0.284 & 1.53 & 0.495 & 0.427 \\
        Instruct-Particulate~\cite{li2026instructparticulate} & 100.0 & 0.711 & 0.678 & 0.599 & 2.43 & 0.962 & 12.5 & 4.60 & 0.252 & 1.48 & 0.599 & 0.528 \\
        \textbf{Ours} & 100.0 & \ranksecond{0.740} & \rankbest{0.707} & \ranksecond{0.648} & \ranksecond{2.07} & \ranksecond{0.962} & \ranksecond{10.2} & \rankbest{2.47} & \rankbest{0.190} & \rankbest{1.10} & \ranksecond{0.635} & \ranksecond{0.593} \\
        GPT-6 Astra~\cite{openai2026gpt6astra} & 100.0 & \rankbest{0.782} & \ranksecond{0.701} & \rankbest{0.656} & \rankbest{1.91} & \rankbest{0.972} & \rankbest{5.10} & \ranksecond{2.90} & \ranksecond{0.196} & \ranksecond{1.11} & \rankbest{0.681} & \rankbest{0.598} \\
        \bottomrule
    \end{tabular}}
\end{table*}

\begin{figure*}[t]
    \centering
    \includegraphics[width=\linewidth]{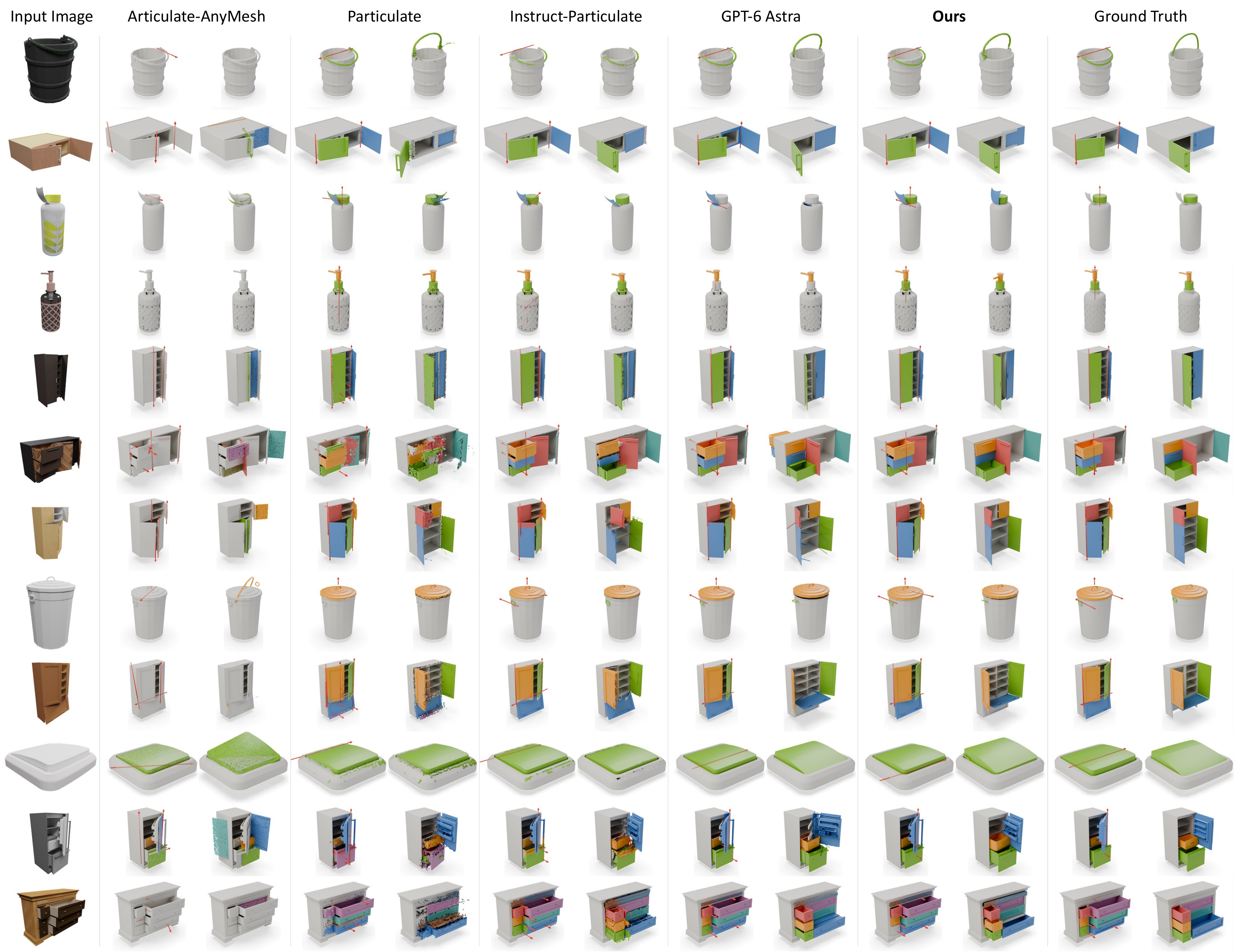}
    \caption{\textbf{Articulators on the same generated meshes.} Every
    method articulates the TRELLIS.2 meshes generated from the input image shown in the first column. Articulate AnyMesh and Particulate run their
    own pipelines end to end. Instruct-Particulate and ours share the same
    kinematic prompts, reasoned by GPT-6 Astra on the mesh. The GPT-6 Astra
    column instead articulates the mesh directly with no step-by-step instruction but the goal itself and output format(see prompt details in \cref{fig:supp-direct-prompt}). For each method, the two columns show its
    predicted parts in two articulation states, with the left one in the given state and the right one articulated to the farthest limit from the input state for all joints, and predicted joint axes
    are annotated in red. The last two columns show the ground-truth asset in the same two
    states, for reference, and its geometry is from the original dataset instead of the generation.}
    \label{fig:supp-qual-trellis2}
\end{figure*}

\paragraph{Raw segmentation outputs.} Several baseline methods have an optional post-processing step after their segmentation: leveraging the
connected-component information to relabel the parts, which exist for Particulate~\cite{li2026particulate}, Articulate AnyMesh~\cite{qiu2025articulateanymesh}, and
Instruct-Particulate~\cite{li2026instructparticulate}. 
We disable this feature for all methods, including ours, and only 
report raw outputs for fair comparison because in many cases, the connected components are well aligned with the articulated part itself after the re-meshing process in the original datasets.

\paragraph{Method inputs on meshes.} With kinematic prompts,
Instruct-Particulate receives the surface point nearest our medoid click, the
ground-truth tree and joint types, and the link names. Without them,
ArticuLatent receives one click per moving part and a typed tree from GPT-6
Astra, which inspects the textured mesh through up to six renders it requests;
Instruct-Particulate uses Gemini~3.5 Flash on four renders; and Articulate
AnyMesh uses GPT-5.6 Sol in place of GPT-4o on its own eight views, with the
ground-truth category. Articulate AnyMesh and the agent see texture,
ArticuLatent reads only geometry, and Particulate and Instruct-Particulate get
the untextured mesh. The 18 object poses with invalid textures fall back to
the untextured mesh. \Cref{sec:supp-agent} describes the agent, and
\cref{fig:supp-agent-prompt} gives its prompt.

\paragraph{Method inputs from images.} The input is one $1024^2$ render from
the front left at $20^\circ$ elevation with a $55^\circ$ field of view.
SINGAPO~\cite{liu2024singapo} uses GPT-5.6 Sol in place of its GPT-4o stage due to the unavailable model version, and
its retrieval stage excludes the object from the test split. We switch the backbone model of Articraft~\cite{zhou2026articraft} to the latest powerful model GPT-6 Astra
with at most 50 turns as a strong baseline to compare with. Other baselines follow their released setups: PAct~\cite{liu2026pact} uses automatic
SAM2~\cite{ravi2025sam} masks with an RMBG-2.0 segmented foreground, URDF-Anything+~\cite{wu2026urdfanythingplus} uses TripoSG~\cite{li2025triposg} to generate mesh of the
whole object, and PhysX-Anything~\cite{cao2025physxanything} runs unchanged. 

\paragraph{Real scans.} The 11 ARCTIC~\cite{fan2023arctic} objects and the 175 AKB-48~\cite{liu2022akb} test objects
give two articulated states per object and 482 joints in total. ARCTIC scans are used as captured (20k--122k faces), and each object is only annotated with one revolute part even though there could be more articulated parts. We follow their original annotation for our evaluation.

\section{Additional Analyses}
\label{sec:supp-analyses}

\subsection{Articulators on Generated Meshes}
\label{sec:supp-articulators}
In this experiment, we further evaluate how the existing methods articulate generated meshes, including the frontier agent GPT-6 Astra.
\Cref{tab:articulators-image} shows quantitative comparison and qualitative examples are shown in \cref{fig:supp-qual-trellis2}.
All baseline methods share the same input: they are given the TRELLIS.2 outputs from the single-image condition that we use in the image-input setting.
Articulate-AnyMesh~\cite{qiu2025articulateanymesh} and Particulate~\cite{li2026particulate} reuse their original inference pipeline.
Instruct-Particulate~\cite{li2026instructparticulate} and ours share the same kinematic prompt that comes from GPT-6 Astra reasoning (the instruction can be found in \cref{fig:supp-agent-prompt}.
For the GPT-6 Astra baseline, we ask it to perform the same task from scratch by instructing the Astra agent to articulate the given textured mesh directly:  we specify the goal, the output format, and constraints only, and it figures how to finish the task itself by running in the local sandbox (see prompt details in \cref{fig:supp-direct-prompt}). 

Among the open-source articulators, ArticuLatent performs best on both part
segmentation and joint estimation, with the highest gIoU$_\text{bbox}$ and
the lowest CD$_\text{part}$, AE, LE, and ArticulateArena~\cite{he2026articulatearena} errors.
\Cref{fig:supp-qual-trellis2} shows where the gap comes from. Particulate and Articulate AnyMesh often
leave a moving part unsegmented or break it into scattered fragments, as on
the sideboard and the dresser. Instruct-Particulate, which receives the same
kinematic prompts as ours, finds the right parts, yet its labels still leak
across part boundaries: on the dresser they spill from one drawer onto its
neighbors and the frame, and on the flat lid in the tenth row they speckle the base below.
Ours follow the seams of the generated mesh and stay close to the ground
truth. These leaks also explain why Instruct-Particulate has higher recall. Labels scattered beyond the true
part enlarge its bounding box, so the part is matched more easily, while the
part itself is less accurate, as CD$_\text{part}$ shows (3.43 versus 2.72).

GPT-6 Astra, a recent proprietary agent with strong 3D capability, is the
strongest reference, and ArticuLatent comes close to it. The two are on par
in segmentation (gIoU$_\text{bbox}$ 0.586 versus 0.603, CD$_\text{part}$ 2.72
versus 2.57) and in the ArticulateArena errors (0.210 versus 0.216), and ours
places the joint pivots more precisely (LE 2.74 versus 3.20\,cm). The largest
gap lies in the axis direction (AE 12.3$^\circ$ versus 6.9$^\circ$). The agent tends to lose track of some articulated parts (as shown in the third and fourth rows in \cref{fig:supp-qual-trellis2}). Its segmentation can still be imperfect: it can under-segment (e.g., the handle of the door in the sixth row and the bins on the fridge door in the eleventh row) and over-segment some boundary region (e.g., the extra space connected to the drawer box in the sixth row and the extra stripe along with the door segmentation in the seventh row).

The agent alone, however, discovers fewer parts than our staged pipeline
recovers from the agent's own kinematic prompts (recall 0.757 versus 0.783).
On the bottle in the third row, for example, it articulates the flip lid but
leaves the cap as part of the body, while ours separates both. When the agent
must cut every part out of the faces and keep track of them itself, it drops
or merges some parts that it identifies when it only has to prompt them.
Letting the agent reason about the structure and our articulator decode the
geometry combines the strengths of both: agentic reasoning and dense
geometric decoding are complementary.

\subsection{Ablation Studies}

\begin{table}[t]
    \centering
    \small
    \caption{\textbf{Ablation of the flow block as upstream features and the effect of positional encoding.} Here we report the segmentation mIoU on voxels by using our segmentation decoder as the probing module in the early stages of our exploration.
    We report the results on the \textit{val split} under the same training steps, with the frozen TRELLIS.2 shape flow and the
    same two-way decoder and partition supervision in every row. (a)~The variant blocks
    of the shape flow model whose output the segmentation decoder reads. (b)~The
    decoder's positional encoding at block 15. These earlier runs are not
    comparable to the tables reported on the test split.}
    \vspace{-0.5em}
    \label{tab:tap-rope}
    \resizebox{\linewidth}{!}{%
    \begin{tabular}{llc}
        \toprule
        & Variant & $\text{mIoU}_\text{voxel}\uparrow$ \\
        \midrule
        \multirow{6}{*}{(a) Flow block}
        & 5  & 0.657 \\
        & 10 & 0.668 \\
        & \textbf{15} & \textbf{0.675} \\
        & 20 & 0.656 \\
        & 25 & 0.654 \\
        & 30 & 0.613 \\
        \midrule
        \multirow{2}{*}{\shortstack[l]{(b) Positional encoding\\(on block 15)}}
        & Add absolute embeddings on prompt-voxels & 0.675 \\
        & \textbf{Add 3D RoPE on all voxels in every attention} & \textbf{0.894} \\
        \bottomrule
    \end{tabular}
    }
\end{table}

\subsubsection{Flow Block and Positional Encoding}
\label{sec:supp-tap-rope}
This ablation studies two design choices in how our decoders read the frozen
TRELLIS.2 shape flow: which of its 30 blocks provides the features most
beneficial for articulation prediction, and how the decoder encodes
positions, where we test the importance of 3D rotary embeddings (RoPE). The
runs come from our early exploration. Each probes the frozen flow with the
segmentation decoder alone, trained for the same number of steps and
evaluated by voxel mIoU on the validation split, so their numbers are not
comparable to the test-split tables. \Cref{tab:tap-rope}(a) varies the block,
with the decoder using an absolute embedding on the prompt voxels only, and
\cref{tab:tap-rope}(b) compares, at block 15, this embedding with 3D RoPE on
all voxels in every attention. We draw two observations.

\paragraph{Middle blocks give the best features.} Accuracy rises from block 5 to a
peak at block 15, the middle of the 30-block flow, and drops most at the last
block. This profile matches what has been observed in generators of other
modalities. In image diffusion U-Nets, the middle decoder blocks give the most
informative features for semantic segmentation~\cite{baranchuk2022ddpmseg}
and semantic correspondence~\cite{tang2023dift,luo2023hyperfeatures}. In
diffusion transformers, linear-probe accuracy peaks at an intermediate block
and then declines~\cite{xiang2023ddae,yu2025repa}, which has motivated
splitting the network into a semantic encoder and a velocity decoder for high
frequencies~\cite{wang2025ddt}. Video diffusion transformers concentrate
temporal correspondence in a few intermediate
layers~\cite{nam2025difftrack}, and in a 3D shape generator, shape
classification from the DiT blocks peaks at an intermediate block before
declining~\cite{luo2026road}. The shared reading is that the first blocks
still encode local structure, the middle blocks have related every token to
the rest of the object, and the last blocks specialize in predicting the
velocity rather than in describing the object. So we choose the middle layer as our frozen feature backbone. 

\paragraph{3D RoPE is essential for segmentation.} Replacing the absolute
embedding on the prompt voxels only with 3D RoPE over all voxels in every layer of our decoder raises mIoU from 0.675 to 0.894.
To segment a part, the decoder must relate the click to every voxel it
attends to, yet the voxel features alone do not say where a voxel lies, and
an absolute embedding on the clicks marks their positions only at the input.
3D RoPE instead encodes the relative position between every pair of tokens in
every attention, so each layer can group voxels by where they lie with
respect to the click by both the spatial adjacency and similarity in each voxel latent.

\subsubsection{Dense Voxel Head for Joint Pivot}
\label{sec:supp-location-ablation}
This ablation validates our readout of the joint pivot in two aspects. 
First, we compare the dense voting results with direct regression from the joint token to show the advantage of our dense prediction head. 
Second, we ablate how much each stage of the
hierarchical readout contributes. 
In \cref{tab:location-decoding}, we measure the location error of non-prismatic joints on the synthetic and
real-scan test splits with ground-truth prompts given. 
The rows in \cref{tab:location-decoding}
compares direct regression alone, voting above tube probability 0.5 with regression
as the fallback, and our full readout, which relaxes the threshold to 0.1
before falling back. We draw two observations.

\begin{table}[t]
    \centering
    \small
    \caption{\textbf{Ablation of the joint pivot readout.} The table reports mean
    location error (cm) of non-prismatic joints on the synthetic and real-scan test splits
    with ground-truth prompts. All readouts come from the same motion decoder.
    \emph{Reg.} regresses the pivot from the joint token, and
    \emph{Votes$_{>\tau}$} takes the median of the axis points projected by the
    child voxels whose tube probability exceeds $\tau$; each arrow falls back
    to the next readout only when no voxel passes the threshold. Bold marks
    the lowest error.}
    \vspace{-0.5em}
    \label{tab:location-decoding}
    \setlength{\tabcolsep}{4pt}
    \begin{tabular}{l cc}
        \toprule
        Readout & Synthetic & Real \\
        \midrule
        Reg. & 2.61 & 5.52 \\
        Votes$_{>0.5}$ $\rightarrow$ Reg. & 0.86 & 3.83 \\
        Votes$_{>0.5}$ $\rightarrow$ Votes$_{>0.1}$ $\rightarrow$ Reg. (ours) & \textbf{0.83} & \textbf{3.72} \\
        \bottomrule
    \end{tabular}
\end{table}

\paragraph{Dense voting greatly improves the pivot accuracy.} Voting above 0.5
alone lowers the location error from 2.61 to 0.86\,cm on synthetic objects and
from 5.52 to 3.83\,cm on real scans. Each voxel locates the axis from its own
neighborhood, and the median over the confident votes is robust to a few wrong ones,
whereas a single token must compress the whole part into one point.

\paragraph{Each stage of the hierarchical readout contributes.} Confident
voxels exist for most joints, 98\% on synthetic objects and 89\% on real scans,
so the first stage carries most of the gain. For the remaining joints, votes
above 0.1 confidence are still more accurate than regression, and relaxing the threshold
before falling back further lowers the error to 0.83 and 3.72\,cm. Overall,
the readout is 3.1$\times$ and 1.5$\times$ more accurate than regression, and
regression remains only as the last resort for the 0.6\% of synthetic and 3\%
of real joints on which no voxel passes 0.1.

\subsubsection{Data Augmentation for Generalization}
\label{sec:supp-augmentation}
Generated meshes and real scans often differ from our training data in two
respects. They may not follow the canonical orientation of the curated
datasets, and, unlike the clean topology of artist-made assets, their surfaces
typically suffer from noise, holes, and fragmented geometry. We therefore
study two data augmentation strategies (details in \cref{sec:supp-training}), designed to address these
discrepancies and close the gap between training data and real applications. 
In \cref{tab:augmentation}, we ablate ArticuLatent trained with no augmentation, with
yaw rotation augmentation, and with both rotation and noisy latent augmentation, and evaluate the model performance on the Lightwheel~\cite{lightwheel2025simready} objects and the real scans~\cite{fan2023arctic,liu2022akb}.

\begin{table}[t]
    \centering
    \small
    \caption{\textbf{Ablation of data augmentation.}
    ArticuLatent trained with no augmentation, with yaw rotation, and also with Gaussian noise on the input shape
    latent to simulate noisy generated or scanned meshes. We evaluate on held-out data unseen in training: the Lightwheel dataset of the
    synthetic test split, and the real eval split, with other train and test settings the same.}
    \vspace{-0.5em}
    \label{tab:augmentation}
    \resizebox{\linewidth}{!}{%
    \begin{tabular}{l ccc ccc}
        \toprule
        & \multicolumn{3}{c}{Lightwheel~\cite{lightwheel2025simready}} & \multicolumn{3}{c}{Real scans} \\
        \cmidrule(lr){2-4} \cmidrule(lr){5-7}
        Augmentation & $\text{mIoU}_{\text{surf}}\uparrow$ & AE ($^\circ$)$\downarrow$ & LE (cm)$\downarrow$
          & $\text{mIoU}_{\text{surf}}\uparrow$ & AE ($^\circ$)$\downarrow$ & LE (cm)$\downarrow$ \\
        \midrule
        None & 0.852 & 16.6 & 1.38 & 0.809 & 19.8 & 4.91 \\
        + Rotation & 0.860 & 13.9 & 1.18 & 0.828 & 19.3 & 4.88 \\
        + Rotation + Noise (ours) & \textbf{0.882} & \textbf{12.1} & \textbf{1.15} & \textbf{0.839} & \textbf{17.4} & \textbf{4.25} \\
        
        \bottomrule
    \end{tabular}}
\end{table}

We observe that the gain appears more on real scans for segmentation, which carry the defects that the noise imitates. In motion
estimation, the two augmentations improve both test sets substantially,
reducing AE from 16.6$^\circ$ to 12.1$^\circ$ and LE from 1.38 to 1.15\,cm on
Lightwheel, and AE from 19.8$^\circ$ to 17.4$^\circ$ and LE from 4.91 to
4.25\,cm on real scans. Without a fixed orientation or a clean surface to rely
on, the decoder must infer the axes from the geometry where the parts meet,
which transfers better to unseen objects, indicating better generalization and robustness with both augmentation added.

\begin{table}[t]
    \centering
    \small
    \caption{\textbf{Inference time per input object} on the image-input
    benchmark. The inference across all methods is timed on a single L40S GPU and local CPUs.}
    \vspace{-0.5em}
    \label{tab:inference-time}
    \resizebox{\linewidth}{!}{%
    \begin{tabular}{llr Hr}
        \toprule
        Method & Stage & Time (s)$\downarrow$ & API cost (\$) \\
        \midrule
        SINGAPO~\cite{liu2024singapo} & end to end  & 120 & -- \\
        MonoArt~\cite{li2026monoart} & end to end & 134 & -- \\
        PAct~\cite{liu2026pact} & end to end & 36 & -- \\
        URDF-Anything+~\cite{wu2026urdfanythingplus} & end to end & 50 & -- \\
        PhysX-Anything~\cite{cao2025physxanything} & end to end & 534 & -- \\
        Articraft~\cite{zhou2026articraft} & end to end & 408 & 1.50 \\
        \midrule

        \multirow{5}{*}{Ours}
        & TRELLIS.2 mesh generation & 128 & -- \\
        & Kinematic prompt (GPT-6 Astra) & 106 & 0.069 \\
        & Prompted articulation & 27 & -- \\
        \midrule
        Particulate~\cite{li2026particulate} & end-to-end & 1 & -- \\
        Instruct-Particulate~\cite{li2026instructparticulate} & prompted articulation & 13 & \tbd \\
        Articulate AnyMesh~\cite{qiu2025articulateanymesh} & end-to-end & 1048 & \tbd \\
        GPT-6 Astra direct~\cite{openai2026gpt6astra} & end-to-end & 131 & \tbd \\
        
        \bottomrule
    \end{tabular}}
\end{table}

\subsection{Inference Time}
\label{sec:supp-time}

\Cref{tab:inference-time} reports the inference time per object on the
image-input benchmark, for the native articulated generators, our pipeline by
stage, and the mesh articulators run on the same TRELLIS.2 meshes.

\paragraph{Image input.} Our full pipeline takes about 4.4 minutes per
object. Most of it is spent in TRELLIS.2 generation and the VLM agent, which
any pipeline built on them shares. Given the kinematic prompt, ArticuLatent
articulates the mesh in 27\,s, 90\% of which goes to the label upsampler and
the mesh projection; the decoders themselves take only a few seconds. Among
the native generators, PAct is the fastest and PhysX-Anything the slowest.
Articraft takes about 7 minutes and is the only one with an API cost, as its
agent iterates the modeling over up to 50 tool-calling turns.

\paragraph{Mesh input.} Given the same prompt, Instruct-Particulate is faster
than ArticuLatent (13 \vs 27\,s), and Particulate, which takes no prompt, runs
in about a second, but both are less accurate.
Articulating a mesh directly with GPT-6 Astra takes about as long as our
prompt and articulation together, while Articulate AnyMesh, which segments
rendered 2D views, is the slowest at over 17 minutes.

\begin{figure}[t]
    \centering
    \includegraphics[width=\linewidth]{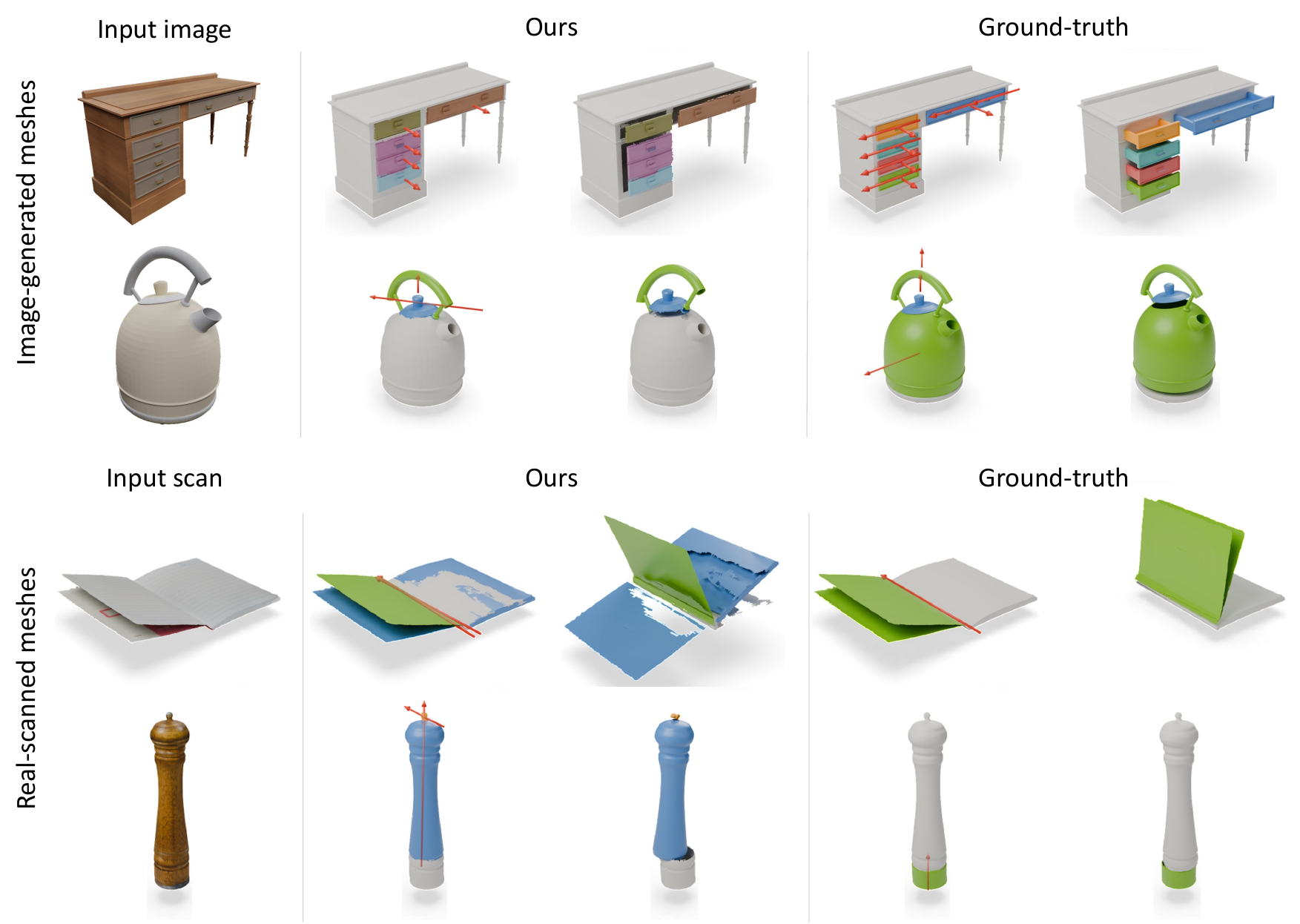}
    \caption{\textbf{Failure cases.} Top: generated meshes. Bottom: real scans. Errors come from four
    sources: the kinematic prompt misses part clicks (desk handles) or adds parts (calendar pages); 
    the segmentor confuses a part with its sub-part or
    merges neighbors (desk drawers, kettle handle); the static root is
    ambiguous (pepper grinder); and the joint axis is tilted (pepper
    grinder).}
    \label{fig:supp-failure}
\end{figure}

\subsection{Failure cases.}
\Cref{fig:supp-failure} shows some typical failures in our approach, which stem from four
sources. 

\paragraph{Kinematic prompts.} 
Our articulator follows the kinematic prompt as given, so structural errors of the agent propagate to the result. 
On the desk example, the agent does not consider the handles movable and misses all six of them. 
On the kettle example, it does not recognize that the kettle lifts off its stand base, which is a very challenging case.
On the calendar case, it prompts two moving pages instead of one. 

\paragraph{Segmentation error.} 
The segmentor may mislabel a part when
the click lands on a small sub-part or when the training data suggest a
different decomposition. On the desk, the dark blue click lands on the handle
of a drawer, so only the handle is segmented as an over-segmentation example, 
and the purple click merges two drawers into one part as an under-segmentation example.
On the kettle, the handle is separated from the body,
since kettle bodies are usually the static remainder in our training data. 
Such ambiguity can be potentially reduced with more guidance (e.g., part descriptions) beyond just spatial prompts.

\paragraph{Root ambiguity.} 
On the pepper grinder, which of the
two parts is the static root is ambiguous: the ground truth fixes the body and
turns the base, whereas ours fixes the base and turns the body. Both of them can be considered correct as the relative motion is the same, yet the evaluation counts the part as wrong. 

\paragraph{Motion joint error.}
The tilted joint axis is one of the biggest error sources in our method, and even a small error can break the functionality it is supposed to have.
As an example, the joint axis of the blue part of the pepper grinder leans away from the vertical. 
How to make the joint axis prediction more reliable is a natural extension for future work.

\subsection{Additional Qualitative Results}
\label{sec:supp-qualitative}

\begin{figure*}[t]
    \centering
    \includegraphics[width=\linewidth]{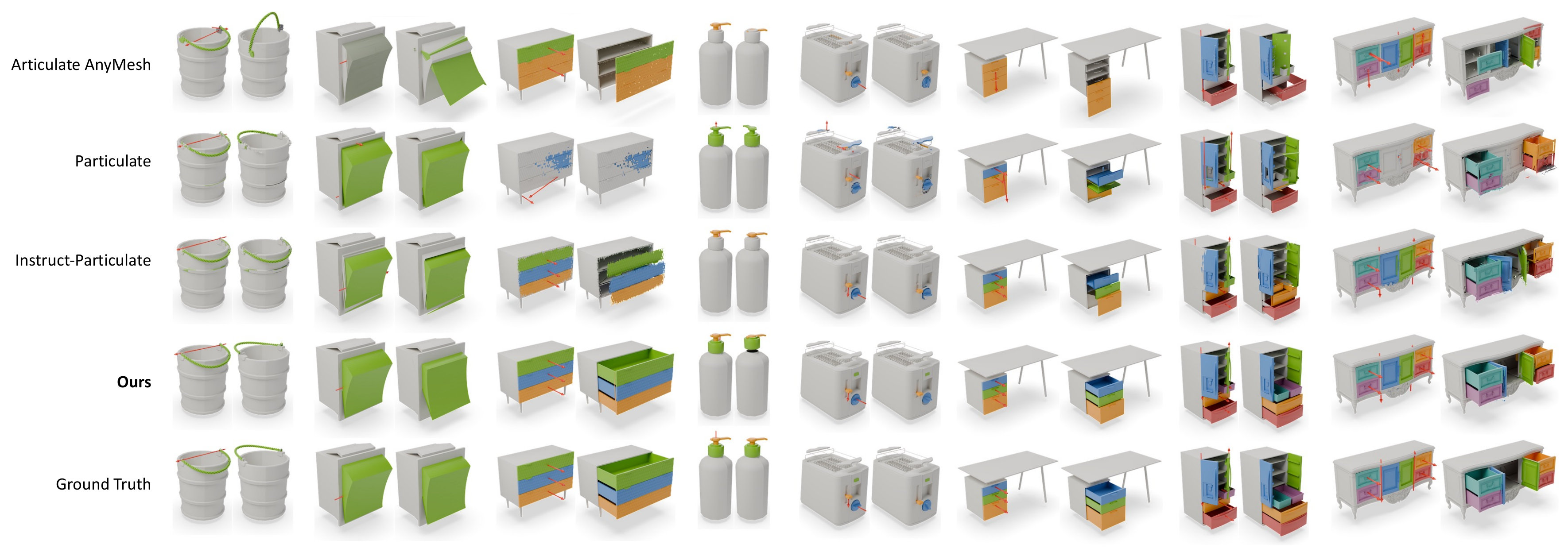}
    \caption{\textbf{Additional qualitative results of articulating synthetic meshes.} Each row shows the input mesh, the articulated objects predicted by each method, and the ground truth. Each object shows the articulation at the input state and its articulated state in each pair. }
    \label{fig:supp-qual-mesh}
\end{figure*}

\begin{figure*}[t]
    \centering
\includegraphics[width=\linewidth]{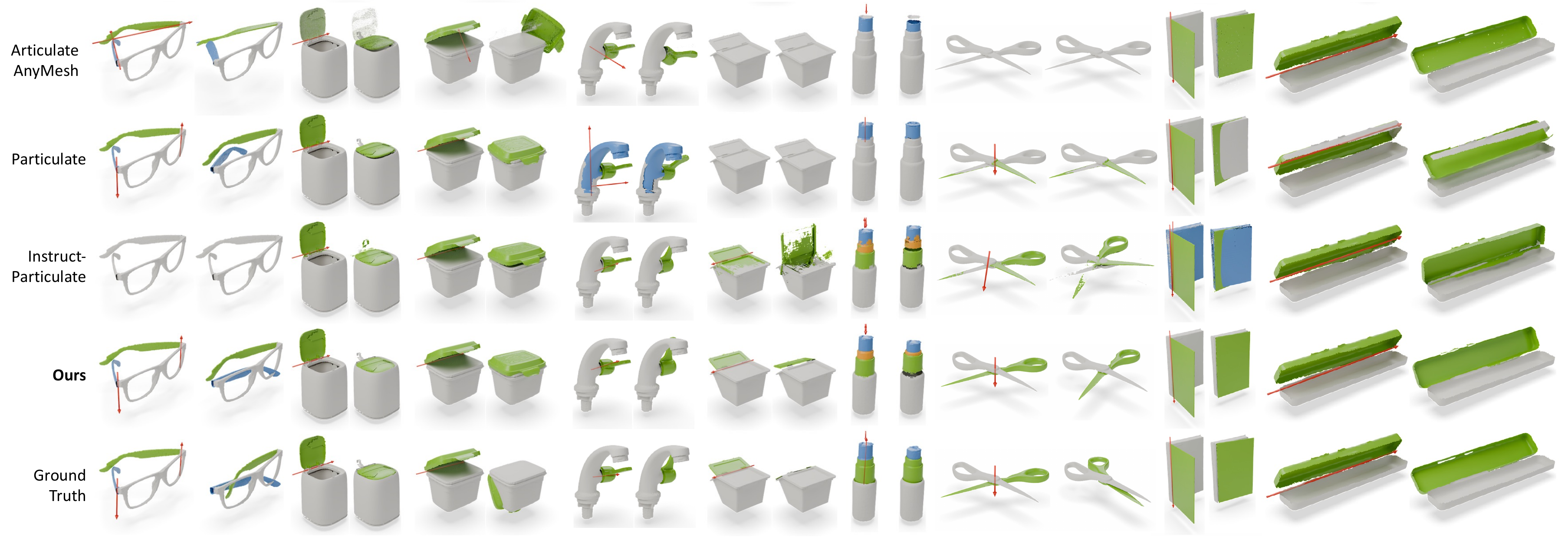}
    \caption{\textbf{Additional qualitative results on real scans} from ARCTIC and AKB-48. Each row shows the input mesh, the articulated objects
predicted by each method, and the ground truth. Each object shows the articulation at the input state and its articulated state in each pair.}
    \label{fig:supp-qual-scan}
\end{figure*}

\begin{figure*}[t]
    \centering
\includegraphics[width=\linewidth]{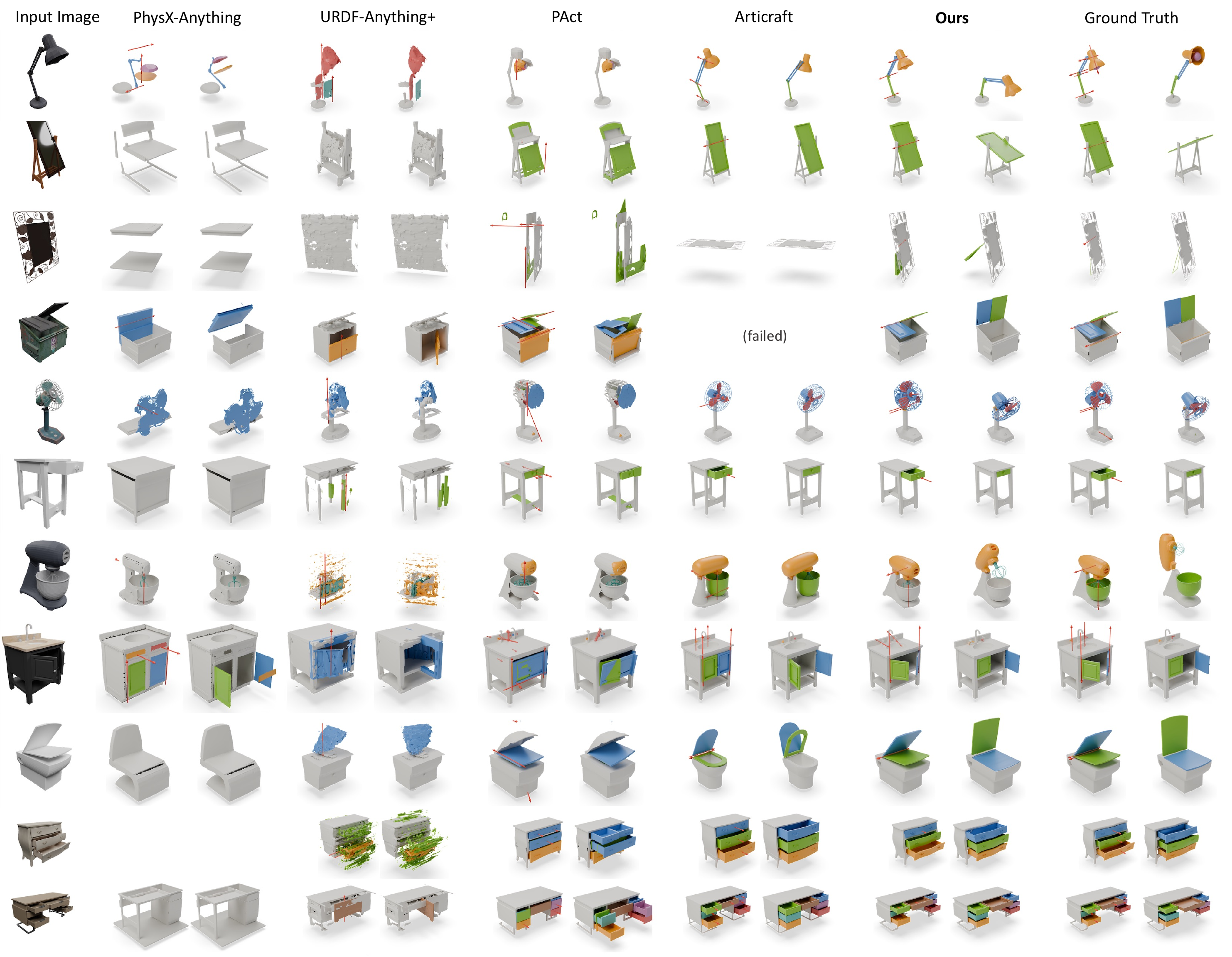}
    \caption{\textbf{Additional qualitative results from a single image input}. Each row shows the input image, the articulated objects generated by each generative baseline method, our results, and the ground truth.}
    \label{fig:supp-qual-image}
\end{figure*}

\Cref{fig:supp-qual-mesh,fig:supp-qual-scan,fig:supp-qual-image} show
more qualitative comparison results on synthetic meshes, real scans, and single image input settings, against the baseline approaches.

\paragraph{Synthetic meshes.} \Cref{fig:supp-qual-mesh} shows that the
baselines mostly fail at part boundaries rather than at the overall
structure. Articulate AnyMesh often merges neighboring parts or misses
small ones, such as the pump head of the bottle and the stacked drawers
of the desk, and a merged part then moves with a single joint.
Particulate and Instruct-Particulate find the right parts more often,
but their segments are speckled and bleed into the body, so a drawer
leaves holes in the cabinet or carries pieces of it along. ArticuLatent
separates thin and small parts cleanly, such as the bucket handle, the
pump head, and adjacent drawers, and its joints closely follow the
ground truth.

\paragraph{Real scans.} On real scans (\cref{fig:supp-qual-scan}), the
noisy surfaces and thin structures widen this gap. The baselines either
miss thin parts, \eg the temples of the glasses, or let a part spread
over the whole object, \eg Particulate segments the entire faucet
spout and Instruct-Particulate the whole book. ArticuLatent keeps such
parts compact and places their hinges correctly, \eg on the glasses and
the container lids. This robustness comes from pairing a strong shape
encoder with our grounding design: the frozen generator describes the
noisy geometry reliably, and the prompted decoders turn each click and
kinematic relation into a compact part and its joint.

\paragraph{Single image.} From a single image
(\cref{fig:supp-qual-image}), the baselines trade geometry for
articulation. PhysX-Anything and URDF-Anything+ often drift from the
input, turning a mirror or a toilet into a chair-like shape or
producing fragmented geometry. PAct keeps the overall shape closer but
mislabels parts, \eg on the fan and the toilet. Articraft produces clean
articulation, yet its geometry is often simplified or misaligned with
the image, \eg the flattened photo frame. ArticuLatent articulates the
mesh generated by TRELLIS.2, so it stays faithful to the input while
recovering fine kinematic chains, such as the lamp arm, the fan head,
and the mixer head.

\begin{figure*}[t]
    \centering
    \fbox{\begin{minipage}{0.96\linewidth}\footnotesize\setlength{\parindent}{0pt}\setlength{\parskip}{0.5em}
\textbf{Task:} produce the articulated object for the mesh in \texttt{/input}: its
static root part, every independently moving rigid part, a segmentation of the
mesh's faces into these parts, the parent tree of joints that connects them,
and each joint's motion type, axis, origin and limits.

\textbf{Inputs} (read-only):\\
-- \texttt{/input/object.glb}: the textured mesh.\\
-- \texttt{/input/geometry.npz}: \texttt{vertices} $(V,3)$ and \texttt{faces} $(F,3)$ of the same mesh, same order.

\textbf{Frame:} the object lies within the unit box $[-0.5, 0.5]^3$, $+Z$ is up, $-Y$ is the front.

\textbf{Output:} call \texttt{submit\_articulated\_object} once, with\\
-- \texttt{schema\_version}: 1.\\
-- \texttt{root\_part\_id}: the id of the static root part.\\
-- \texttt{parts}: every part, root included, as \{\texttt{id}, \texttt{description}\}; ids are unique strings.\\
-- \texttt{face\_labels\_path}: a \texttt{.npy} file under \texttt{/workspace} holding a 1-D array of part-id strings of
length $F$; element $i$ is the part of face $i$ of \texttt{/input/geometry.npz}. Every face belongs to
exactly one part, and every part has at least one face.\\
-- \texttt{joints}: one per part other than the root, \{\texttt{parent\_part\_id}, \texttt{child\_part\_id}, \texttt{motion\_type},
\texttt{axis}, \texttt{origin}, \texttt{lower}, \texttt{upper}\}; together they form one tree rooted at \texttt{root\_part\_id}.\\
\hspace*{1.5em}-- \texttt{motion\_type}: \texttt{revolute}, \texttt{continuous} or \texttt{prismatic}.\\
\hspace*{1.5em}-- \texttt{axis}: direction of motion in the frame above (non-zero 3-vector); the rotation axis for
revolute and continuous, the sliding direction for prismatic.\\
\hspace*{1.5em}-- \texttt{origin}: a point on the rotation axis for revolute and continuous; a point on the part
for prismatic. Within $[-0.75, 0.75]^3$.\\
\hspace*{1.5em}-- \texttt{lower}, \texttt{upper}: the motion range relative to the CURRENT pose (current $=0$), with
\texttt{lower} $\le 0 \le$ \texttt{upper}; radians for rotation (positive = right-hand rule about $+$\texttt{axis}),
object-frame length units for translation (positive = along $+$\texttt{axis}). \texttt{continuous}:
\texttt{lower} $=-3.14159$, \texttt{upper} $=3.14159$.
    \end{minipage}}
    \caption{\textbf{Prompt for GPT-6 Astra articulating a mesh directly.} The
    instruction for the last row of \cref{tab:articulators-image}. Unlike
    \cref{fig:supp-agent-prompt}, the agent receives no kinematic structure and
    returns the whole articulated object: the parts as face labels of the
    generated mesh, the tree, and every joint's type, axis, origin, and limits.
    It runs in the same sandbox and tools as the kinematic agent
    (\cref{sec:supp-agent}), at low reasoning effort, with at most 50 turns, 50
    commands, and 16 images per object.}
    \label{fig:supp-direct-prompt}
\end{figure*}

\end{document}